\documentclass[11pt]{article}

\usepackage[preprint]{acl}

\usepackage{times}
\usepackage{latexsym}

\usepackage{graphicx}

\usepackage{tcolorbox}
\usepackage{listings}
\usepackage{float}
\usepackage{longtable}

\usepackage{booktabs}
\usepackage{multirow}
\usepackage[T1]{fontenc}

\usepackage[utf8]{inputenc}

\usepackage{microtype}

\usepackage{graphicx}
\usepackage{booktabs}
\usepackage[table]{xcolor}
\usepackage{ragged2e} %
\usepackage{amsmath}

\usepackage{tcolorbox}
\usepackage{xcolor}
\usepackage{pifont}

\newcommand{\cmark}{\textcolor{green!70!black}{\ding{51}}} 
\newcommand{\xmark}{\textcolor{red!70!black}{\ding{55}}}   

\title{ST-Crisis: A Diagnostic Benchmark for Spatiotemporal Grounding in Crisis Communication }

\author{
  \textbf{Do Thi Bich Ngan\textsuperscript{\(\spadesuit\)}}%
  \thanks{Equal contribution.}
  \quad
  \textbf{Nikhitha Rayabarapu\textsuperscript{\(\spadesuit\)}}%
  \footnotemark[1]
  \quad
  \textbf{Xiaoying Song\textsuperscript{\(\spadesuit\)}}%
  \footnotemark[1]
  \quad
  \textbf{Anirban Saha Anik\textsuperscript{\(\spadesuit\)}}
  \\
  \textbf{Jinyu Liu\textsuperscript{\(\spadesuit\)}} \quad
  \textbf{Qitao Tan\textsuperscript{\(\clubsuit\)}} \quad
  \textbf{Vanessa Frias-Martinez\textsuperscript{\(\diamondsuit\)}} \quad
  \textbf{Lingzi Hong\textsuperscript{\(\spadesuit\)}}
  \\[5pt]
  \textsuperscript{\(\spadesuit\)}University of North Texas
  \quad
  \textsuperscript{\(\clubsuit\)}University of Georgia
  \quad
  \textsuperscript{\(\diamondsuit\)}University of Maryland
  \\[4pt]
  {\fontsize{8}{10}\selectfont\ttfamily
  \{ngando2, nikhitharayabarapu, xiaoyingsong,
  anirbansahaanik, jinyuliu\}@my.unt.edu
  }
  \\
  {\fontsize{8}{10}\selectfont\ttfamily
  qitaotan@uga.edu, vfrias@umd.edu, lingzi.hong@unt.edu
  }
}
\tcbuselibrary{skins,breakable}

\begin{document}
\maketitle
\setlength{\textfloatsep}{1pt}



\begin{abstract}
During crisis events, large volumes of situational awareness (SA) information are shared across heterogeneous platforms, providing valuable insights into rapidly evolving conditions and needs. 
Current systems use such information through aggregation to generate insights for decision-making. However, few studies have systematically examined how this information can be leveraged to address users’ specific information needs.
LLMs have been applied to crisis information retrieval and response generation, but their ability to synthesize and reason with spatiotemporal signals in situational awareness information remains underexplored.

We introduce ST-Crisis \footnote{Anonymous repository: \url{https://anonymous.4open.science/r/ST-Crisis-Dataset-benchmark-D642/}. Public release upon acceptance.}, a benchmark dataset designed to evaluate spatiotemporal grounding and reasoning in crisis response. The dataset contains situational awareness posts paired with related crisis need queries.
We conduct a diagnostic evaluation of vanilla LLMs and spatiotemporally grounded RAG models with ST-Crisis, revealing the strengths and limitations of current models in the retrieval and reasoning with spatiotemporal signals in crisis communication. 
\end{abstract}

\section{Introduction}


Crisis events cause rapid changes in the environment, forcing citizens and stakeholders to constantly report threats and request assistance across platforms, particularly social media \cite{jafar2023social, hunt2022monitoring}. 
Many of these communications take the form of situational awareness (SA) posts, which describe local conditions, resource constraints, response actions, and damage assessments~\cite{alam2021humaid}.
Such content helps understand evolving crises and supports public information needs and emergency response efforts~\cite {mccreadie2023crisisfacts}.



\begin{table*}[!h]
\renewcommand{\arraystretch}{1.3}
\centering
\small
\resizebox{\textwidth}{!}{
\begin{tabular}{llcll}

\toprule
\textbf{Study} &
\textbf{Task} &
\textbf{Crisis Context} &
\textbf{ST Data} &
\textbf{ Evaluation} \\
\midrule
HumAID \cite{alam2021humaid} &
SA tweet classification &
\cmark &
Natural language text &
Macro-F1 \\

AIDR \cite{10.1145/2567948.2577034} &
Crisis tweet classification &
\cmark &
Natural language text &
AUC \\

Crisis QA \cite{hong2025dynamic} &
Crisis knowledge QA &
\cmark &
Natural language text &
Response quality and consistency \\

POI QA \cite{han2025dataset} &
Spatiotemporal POI QA  &
\xmark  &
Trajectory-grounded POI text &
HR@10, NDCG \\

H3-MOSAIC \cite{liu2025h3} &
Semantic place classification  &
\xmark &
Multimodal H3 grids &
Accuracy, Cohen's $\kappa$\\

Terra \cite{chen2024terra} &
Multimodal Earth ST modeling  &
\xmark &
Gridded time series &
MAE, RMSE  \\

LargeST \cite{liu2023largest} &
Traffic forecasting  &
\xmark &
Sensor time series&
MAE, RMSE, MAPE \\

Traffic4CAST \cite{eichenberger2022traffic4castneurips2021} &
Traffic forecasting  &
\xmark &
Gridded traffic tensors &
MSE / RMSE \\

\midrule
\textbf{ST-Crisis} &
\textbf{Situation-aware QA} &
\textbf{\cmark} &
\textbf{Natural language text} &
\textbf{ST Reasoning Correctness, Relevance, Factuality} \\
\bottomrule
\end{tabular}}
\caption{Existing studies either use LLMs for classification or summarization of situational awareness (SA) information, or respond to need queries without integrating spatiotemporal (ST) reasoning. ST-reasoning benchmarks focus on structured data and performance-oriented tasks.  ST-Crisis targets the diagnostic evaluation of QA that integrates spatiotemporal reasoning in crisis contexts.}
\label{tab:st_benchmarks}
\end{table*}

Prior systems aggregate and analyze SA posts for tasks such as need classification~\cite{alam2018crisismmd} and damage assessment~\cite{nguyen2017damage}. But these approaches cannot address specific user needs. LLMs have been used in retrieving and synthesizing information to generate responses to address information needs in crisis~\cite{otal2024llm,song2025dynamic}. However, their ability to reason over spatiotemporal crisis signals remains underexplored. 
For example, answering a query such as “Which shelters can accommodate people?” requires aggregating reports mentioning potential shelters (e.g., “The sports facilities of XX School are being used as a temporary shelter” or “There is ample space at XXX”) and grounding them with respect to specific locations and relevant time frames. Benchmarks have been developed to evaluate the spatiotemporal reasoning capability of LLMs, but they primarily focus on forecasting and mobility-related tasks. Few studies have examined LLMs’ ability to accurately incorporate and reason over situational awareness information with spatial and temporal details.

A major challenge in developing crisis response systems with spatiotemporal reasoning is the lack of benchmark datasets. Most existing crisis datasets are social media data curated by keywords, in which only a small proportion of SA posts contain sufficient spatial or temporal cues~\cite{mccreadie2019trec, ofli2020analysis}. Additionally, these datasets contain sampled crisis posts and were curated to include either SA posts or crisis need (CN) queries. Few datasets support the retrieval
and reasoning of SA posts for CN queries.

To address this gap, we first construct an SA dataset, in which SA posts are enriched with explicit spatial and temporal information. Based on these enriched SA posts, we generate a set of CN queries.
These synthetic CN queries are paired with SA posts to form a unified benchmark dataset, \textbf{ST-Crisis}, for systematically evaluating LLMs’ ability to reason over spatiotemporal information in situational reports and generate accurate, relevant responses to crisis-need queries. 

Then, we introduce a diagnostic RAG-based framework to evaluate the performance of state-of-the-art LLMs with \textbf{ST-Crisis}. The framework evaluates model performance along two dimensions: (i) retrieval accuracy in identifying relevant situational evidence under spatial and temporal constraints, and (ii) the quality of synthesized responses generated from retrieved information in relevance, factuality, and spatiotemporal correctness. 

Our contributions are twofold: (1) We introduce \textbf{ST-Crisis}, the first benchmark for spatiotemporal grounding in crisis response for developing and evaluating the spatiotemporal capabilities of crisis response systems. (2) We propose \textbf{a diagnostic RAG-based evaluation} that disentangles semantic, spatial, and temporal signals to crisis response and evaluates current LLMs.

\section{Related Work}
This section reviews three related areas: traditional NLP systems for aggregated spatiotemporal analysis of situational information, LLM-based approaches for responding to user need queries without incorporating spatiotemporal context, and benchmarks for evaluating LLMs’ spatiotemporal reasoning. Table \ref{tab:st_benchmarks} presents the distinctive contribution of our work.

\noindent \textbf{Aggregated Analysis of Situational Information} 
Prior work analyzes situational information in social media posts for crisis decision-making. For example, \citet{alam2021crisisbenchbenchmarkingcrisisrelatedsocial} and \citet{yu2022multi} explored humanitarian information extraction and classification. 
Spatiotemporal information in crisis posts is typically used to conduct aggregated analyses at varying levels of granularity to support decision-making~\cite{hong2018information,mccreadie2023crisisfacts}.
Several studies have utilized spatiotemporal information for structured prediction and retrieval tasks such as location-mention recognition~\cite{khanal2022identification} and actionable information retrieval~\cite{mccreadie2019trec}. However, these approaches cannot address user-specific information needs.

\noindent \textbf{LLMs to Address Crisis Information Needs} LLMs have been utilized to build crisis management and response support platforms to retrieve and synthesize information for urgent needs~\cite{otal2024llm, 10710254, article}. Recent studies have also explored LLM-based geospatial reasoning systems for spatial question answering and situational analysis \cite{mai2021geographic, gupta2024geode}. However, systems capable of reasoning over situational information at fine-grained spatiotemporal resolutions remain limited~\cite{hong2025dynamic,kedia2022technologies}, and spatiotemporal reasoning in crisis response remains underexplored.

\noindent \textbf{Spatiotemporal Reasoning Benchmarks}
Prior spatiotemporal benchmarks have primarily focused on structured data sources and performance-oriented tasks outside of crisis contexts. Existing work spans domains such as urban mobility (e.g., H3-MOSAIC~\cite{liu2025h3}, LargeST~\cite{liu2023largest}, traffic sensing (Traffic4CAST)~\cite{eichenberger2022traffic4castneurips2021}, climate simulation (ClimateBench)~\cite{https://doi.org/10.1029/2021MS002954}, and global earth systems (Terra)~\cite{chen2024terra}. Particularly, spatiotemporal information in most datasets is represented in structured forms such as grids, trajectories, or time series. Their evaluation centers on the accuracy of forecasting, prediction, or ST-aware question answering.
These benchmarks do not address crisis response settings, where models must retrieve evidence under spatial and temporal constraints and synthesize it into relevant, spatiotemporally accurate responses.

\begin{figure*}
    \centering
    \includegraphics[width=\linewidth]{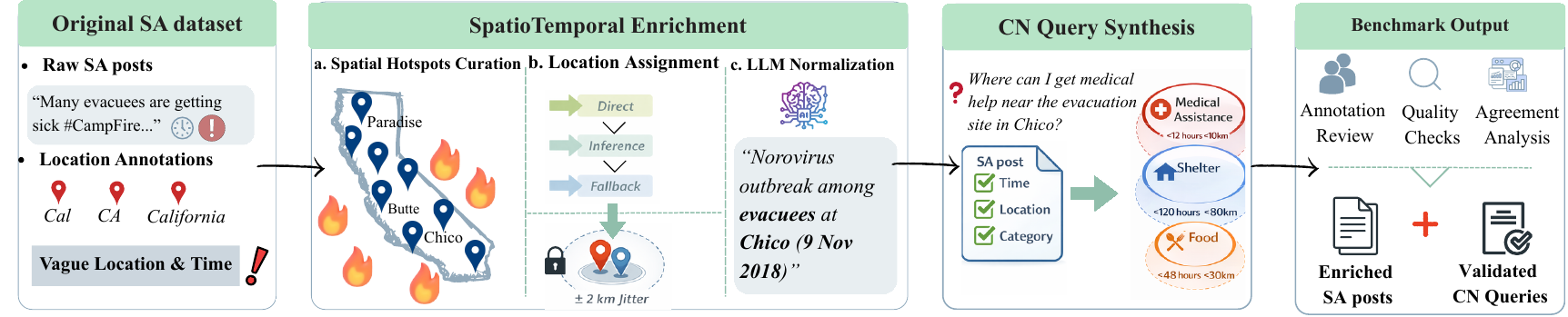}
    \caption{Overview of the ST-Crisis synthesis pipeline using wildfire examples. Raw SA posts with vague spatial and temporal references are enriched through hotspot curation, location assignment, and LLM-based normalization. The enriched posts are then used to synthesize CN queries with controlled spatiotemporal constraints, followed by annotation, quality checks, and agreement analysis. Generated CN queries are manually validated for answerability, grounding, specificity, and relevance. The final outputs consist of spatiotemporally enriched SA posts and human-validated CN queries.}
    \label{fig:synthesis pipeline}
\end{figure*}

\section{ST-Crisis Benchmark}
We construct a dataset by enriching existing SA posts with temporal and geographic information and creating corresponding CN queries. This dataset supports the retrieval of relevant situational information under spatiotemporal constraints and the generation of responses.

The enrichment of SA posts is intended to support systematic evaluation of spatiotemporal reasoning capabilities. Social media data often lacks explicit temporal and geographic information. Although many other data sources, such as emergency reports, official incident logs, and community information updates, contain rich spatiotemporal information, they are often difficult to access for research purposes.
Enriching spatiotemporal information in social media SA posts allows us to preserve realistic crisis-related content while creating a dataset with enough samples and sufficient spatiotemporal information for system development and evaluation.

CN queries are generated based on SA posts to ensure sufficient [query, posts] pairs for constructing ground truth to evaluate retrieval accuracy and generated response quality. 

\subsection{Enrichment of SA Data}
We build our dataset based on IDRISI-RE \cite{rsuwaileh2023idrisire}, a manually labeled dataset designed for fine-grained location mention identification in crisis-related social media content from Twitter (now X).
It contains tweets from multiple natural disasters, including floods, earthquakes, and wildfires, spanning a wide geographical area.
IDRISI-RE is particularly well-suited for crisis spatiotemporal analysis, as it provides detailed span-level annotations of location expressions and humanitarian labels assigned according to the HumAID classification system \cite{alam2021humaid}.
We focus on the U.S. subset of IDRISI-RE, specifically tweets related to the 2017 hurricane Harvey, 2018 California wildfires, 2019 Midwestern U.S. floods, which serve as the foundation for constructing our spatiotemporally enriched benchmark dataset. Figure \ref{fig:synthesis pipeline} shows the synthesis pipeline.


\noindent \textbf{Spatial Information Enrichment} 
Many social media SA posts lack sufficient spatial information. Although the IDRISI-RE provides location annotations, many posts remain spatially ambiguous. This ambiguity limits spatiotemporal reasoning by weakening links between queries and their contextual background. 
We adopt the following steps to enrich the location. 

(1) Spatial Hotspots Curation.
To reduce spatial ambiguity and standardize location representation, we curate crisis-specific spatial hotspots, including regions, counties, cities, and response facilities directly involved in major events (Appendix~\ref{app:spatial-hotspots}). Following prior work on location filtering and region-focused processing~\cite{amin2024city, wu2020slimrgbd}, this restricts spatial inference to verified geographic units, reducing noise and improving the interpretability of spatiotemporal reasoning evaluation.

(2) Location Assignment. Locations are assigned using a hierarchical strategy. It prioritizes direct matches with verified geographic hotspots when the post explicitly mentions a place name. Otherwise, the location is inferred using crisis-specific contextual cues, including wildfire event names (e.g., Camp), regional references (e.g., NorCal/SoCal), hurricane-related regional mentions (e.g., Houston Metro or Coastal Texas), and flood-affected regions (e.g., Eastern Nebraska or Western Iowa). In cases where only broad geographical references are made, the location is assigned to crisis-specific regional routing or coarse geographic grounding (see Appendix \ref{app:hier-assign}). This design maintains the traceability and explainability of the location assignment, while the assignment of geographic unit is slightly perturbed to protect user privacy (Details in Appendix \ref{app:coor-pert}). Detailed enrichment examples and the distribution of location annotations before and after enrichment are provided in Appendix \ref{app:before_after_en}. 




\noindent \textbf{Time Assignment} For temporal information, we preserve the original tweet timestamps without further modification, as the metadata provides reliable temporal cues for situational relevance during the crisis (e.g., \texttt{2018-11-10 05:55:39+0000}). While posting time may not always exactly reflect when the described situation occurred due to delayed reporting or ongoing impacts, it remains temporally appropriate for modeling relative urgency and event progression. In our dataset, timestamps overlap with the active period and immediate aftermath of multiple crisis events  including Hurricane Harvey (2017), the California Wildfires (2018), and the Midwestern U.S. Floods (2019) (Validated in Appendix \ref{app:temp-info}). Temporal information is subsequently contextualized through LLM-based normalization in later processing stages.


\noindent \textbf{LLM Normalization}
To improve clarity, we rephrase each SA post using an LLM, following GLAN-style synthetic normalization~\cite{li2024syntheticdataalmostscratch}. The LLM is constrained to preserve the original meaning and use only information from the tweet and assigned spatiotemporal metadata, without adding new factual claims. This produces more consistent SA texts for retrieval and inference; examples are shown in Appendix~\ref{app:text-normalization}, Table~\ref{tab:sa_enrichment_examples}.

\subsection{CN Query Synthesis}
\label{sec:cn-query-synthesis}
Based on the enriched SA dataset, we construct corresponding CN queries. The CN generation process combines humanitarian needs classification with LLM-based query generation. 

We use the situational awareness labels provided in IDRISI-RE, derived from the CrisisLex \cite{olteanu2014crisislex} and Sphere Handbook \cite{1360017285928242304} classification systems, to determine the functional intent of each post.
The SA labels serve as constraints at the needs level, limiting the scope of CN query generation in subsequent processing steps. 

%
CN queries are generated from SA posts through a controlled LLM-based generation process. 
The generation process adheres to the following rules: (i) each SA generates at most one CN query; (ii) the CN preserves the spatiotemporal consistency of the original SA post within predefined need-specific distance and time thresholds; and (iii) Non-action-oriented SAs are labeled as SKIP. This approach allows for the generation of natural-sounding CN queries while ensuring the consistency and controllability necessary for diagnostic evaluation. 
Details on CN generation, and CN--SA ground-truth construction are provided in Appendix~\ref{app:cn-synthesis}. 

\subsection{ST-Crisis Quality Evaluation}
We conduct the following evaluations to ensure the constructed dataset is both representative of real-world crisis situations and suitable for assessing spatiotemporal reasoning in crisis response tasks.

\begin{table}[t]
\centering
\scriptsize
\setlength{\tabcolsep}{4pt}
\renewcommand{\arraystretch}{0.78}

\begin{tabular}{l l c}
\toprule
\textbf{Dimension} & \textbf{Metric} & \textbf{Score (\%)} \\
\midrule
\multirow{2}{*}{Temporal}
& Temporal Coverage & 95.21 \\
& Time Correctness  & 94.08 \\
\midrule
\multirow{2}{*}{Spatial}
& Place Coverage    & 99.14 \\
& Place Correctness & 91.72 \\
\midrule
\multirow{2}{*}{Content}
& Content Relevance & 100 \\
& Content Accuracy  & 98.72 \\
\bottomrule
\end{tabular}

\caption{Final SA enrichment quality (aggregated)}
\label{tab:sa_quality}
\end{table}
\noindent \textbf{Quality of Spatiotemporal Enrichment} To ensure that the data enrichment process clarifies spatiotemporal signals without distorting the original content, we conduct a manual quality assessment on the enriched SA dataset. Data quality is evaluated along temporal, spatial, and content dimensions, covering temporal coverage and correctness, spatial coverage and correctness, and content relevance and accuracy, consistent with prior studies~\cite{yang2019social, zhu2020analysis}. Two independent annotators evaluate the quality according to a unified set of guidelines, and disagreements are resolved through discussion. Detailed evaluation criteria and annotation guidelines are provided in Appendix \ref{app:sa-eva}.

Table \ref{tab:sa_quality} shows that the enriched dataset achieves high-quality spatiotemporal augmentation, with strong temporal and spatial correctness scores above 91\%. In addition, the enrichment process preserves semantic fidelity, achieving 100\% relevance and 98.72\% content accuracy. 

\noindent \textbf{Quality of Synthesized CN Queries} CN query quality is evaluated based on four criteria: \textit{Answerability}, \textit{Groundedness}, \textit{Specificity}, and \textit{Relevance}~\cite{ghanem2022questiongenerationreadingcomprehension, ousidhoum2022varifocalquestiongenerationfactchecking, honovich2022true}. Across all dimensions, the generated CN queries achieve
high evaluation scores (all above 1.92/2.00) with substantial inter-annotator agreement ($\kappa \geq 0.74$). High groundedness and relevance scores indicate strong alignment with the source SA content. Detailed evaluation criteria, annotation guidelines, representative CN--SA pairings examples, and metric-specific results are provided in Appendix~\ref{app:cn-eva}. 

\begin{table*}[t]
\centering
\tiny
\setlength{\tabcolsep}{2.0pt} 
\renewcommand{\arraystretch}{1.0}
\tiny
\resizebox{\textwidth}{!}{
\begin{tabular}{llccc|cc|ccc|cc|ccc|cc}
\toprule
\multirow{2}{*}{\textbf{Scenario}} 
& \multirow{2}{*}{\textbf{Method}} 
& \multicolumn{5}{c|}{\textbf{Setting A}}
& \multicolumn{5}{c|}{\textbf{Setting B}}
& \multicolumn{5}{c}{\textbf{Setting C}} \\
\cmidrule(lr){3-7} \cmidrule(lr){8-12} \cmidrule(lr){13-17}
&& \textbf{P} & \textbf{R} & \textbf{F1} & \textbf{Sp.$\downarrow$} & \textbf{Tmp.$\downarrow$}
& \textbf{P} & \textbf{R} & \textbf{F1} & \textbf{Sp.$\downarrow$} & \textbf{Tmp.$\downarrow$}
& \textbf{P} & \textbf{R} & \textbf{F1} & \textbf{Sp.$\downarrow$} & \textbf{Tmp.$\downarrow$} \\
\midrule

\multirow{4}{*}{\textbf{Hurricane}}
& Vanilla-RAG 
& 0.36 & 0.21 & 0.17 & 29.63 & 41.98
& 0.36 & 0.21 & 0.17 & 29.63 & 41.98
& 0.36 & 0.21 & 0.17 & 29.63 & 41.98 \\

& Temporal-RAG 
& 0.26 & 0.12 & 0.10 & 32.64 & \textbf{18.24}
& 0.27 & 0.14 & 0.12 & 31.78 & \textbf{19.69}
& 0.31 & 0.17 & 0.14 & 31.44 & \textbf{24.02} \\

& Spatial-RAG 
& 0.37 & 0.24 & 0.20 & \textbf{18.89} & 41.09
& 0.39 & 0.25 & 0.26 & \textbf{19.26} & 42.24
& 0.41 & 0.26 & 0.22 & \textbf{20.20} & 41.20 \\

& ST-RAG
& \textbf{0.50} & \textbf{0.25} & \textbf{0.25} & 22.21 & 30.24
& \textbf{0.51} & \textbf{0.26} & \textbf{0.26} & 23.26 & 32.00
& \textbf{0.55} & \textbf{0.28} & \textbf{0.28} & 25.23 & 33.46 \\

\midrule

\multirow{4}{*}{\textbf{Wildfire}}
& Vanilla-RAG 
& 0.30 & 0.09 & 0.10 & 27.74 & 37.91
& 0.30 & 0.09 & 0.10 & 27.74 & 37.91
& 0.30 & 0.09 & 0.10 & 27.74 & 37.91 \\

& Temporal-RAG 
& 0.23 & 0.07 & 0.07 & 27.41 & \textbf{5.99}
& 0.26 & 0.07 & 0.08 & 27.72 & \textbf{7.55}
& 0.30 & 0.09 & 0.09 & 27.32 & \textbf{10.30} \\

& Spatial-RAG 
& 0.31 & 0.08 & 0.10 & \textbf{19.71} & 36.99
& 0.32 & 0.08 & 0.10 & \textbf{19.97} & 37.52
& 0.33 & 0.09 & 0.11 & \textbf{20.43} & 38.00 \\

& ST-RAG
& \textbf{0.49} & \textbf{0.16} & \textbf{0.17} & 21.73 & 16.20
& \textbf{0.51} & \textbf{0.17} & \textbf{0.18} & 22.11 & 19.06
& \textbf{0.56} & \textbf{0.18} & \textbf{0.20} & 22.89 & 23.01 \\

\midrule

\multirow{4}{*}{\textbf{Flood}}
& Vanilla-RAG 
& 0.29 & 0.13 & 0.15 & 27.02 & 35.55
& 0.29 & 0.13 & 0.15 & 27.02 & 35.55
& 0.29 & 0.13 & 0.15 & 27.02 & 35.55 \\

& Temporal-RAG 
& 0.19 & 0.07 & 0.09 & 29.98 & \textbf{12.13}
& 0.19 & 0.08 & 0.09 & 29.39 & \textbf{12.51}
& 0.23 & 0.09 & 0.11 & 29.59 & \textbf{15.77} \\

& Spatial-RAG 
& 0.46 & 0.23 & 0.25 & \textbf{17.74} & 35.19
& 0.48 & 0.24 & 0.26 & \textbf{18.35} & 34.45
& 0.49 & 0.25 & 0.27 & \textbf{18.99} & 35.03 \\

& ST-RAG
& \textbf{0.76} & \textbf{0.34} & \textbf{0.42} & 22.73 & 28.32
& \textbf{0.77} & \textbf{0.35} & \textbf{0.43} & 22.99 & 28.91
& \textbf{0.79} & \textbf{0.35} & \textbf{0.43} & 23.64 & 29.47 \\

\bottomrule
\end{tabular}
}
\caption{Retrieval performance and spatiotemporal alignment across Hurricane, Wildfire, and Flood scenarios under different weighting settings. 
\textit{Precision} (P), \textit{Recall} (R), and \textit{F1} evaluate retrieval quality, while Spatial alignment (Sp.$\downarrow$) and Temporal alignment (Tmp.$\downarrow$) measure geographic distance (km) and temporal deviation (hours) between retrieved evidence and queries. Lower alignment values indicate stronger spatiotemporal grounding. Vanilla-RAG does not incorporate spatial or temporal signals; therefore, results remain identical across settings.}
\label{tab:retrieval-all-scenarios}

\end{table*}





\begin{table}[t]
\centering

\label{tab:traditional_methods}
\resizebox{\linewidth}{!}{
\begin{tabular}{lcccccc}
\toprule
\textbf{Method} & \textbf{P} & \textbf{R} & \textbf{F1} & \textbf{Sp$\downarrow$} & \textbf{Tmp$\downarrow$} \\
\midrule

Keyword Retrieval  & 0.26 & 0.07 & 0.08 & 157.19 & 114.15 \\
BM25 Retrieval  & 0.25 & 0.08 & 0.08 & 210.30 & 106.25 \\
Keyword + Category Filtering  & 0.35 & 0.11 & 0.12 & 110.05 & 180.92 \\
BM25 + Category Filtering  & 0.33 & 0.12 & 0.12 & 225.77 & 105.37 \\
Keyword + NER Filtering  & 0.25 & 0.07 & 0.08 & 115.59 & 160.62 \\
BM25 + NER Filtering & 0.26 & 0.08 & 0.08 & 174.31 & 110.52 \\
\bottomrule
\end{tabular}}
\caption{Comparison of traditional humanitarian information extraction methods on the \textbf{Wildfire} subset.}
\label{tab:traditional_IE_method}
\end{table}

\section{Diagnostic Evaluation Methods}

\begin{table*}[t]
\centering
\setlength{\tabcolsep}{1.8pt} 
\renewcommand{\arraystretch}{0.8}
\tiny

\resizebox{\textwidth}{!}{%

\begin{tabular}{ll|ccc|ccc|ccc|ccc|ccc|ccc}
\toprule

\multirow{2}{*}{Method} &
\multirow{2}{*}{Setting} &

\multicolumn{3}{c|}{L3.1-8B} &
\multicolumn{3}{c|}{L4-17B} &
\multicolumn{3}{c|}{Qwen-7B} &
\multicolumn{3}{c|}{Qwen-32B} &
\multicolumn{3}{c|}{Ministral-8B} &
\multicolumn{3}{c}{Mistral-24B} \\

\cmidrule(lr){3-5}
\cmidrule(lr){6-8}
\cmidrule(lr){9-11}
\cmidrule(lr){12-14}
\cmidrule(lr){15-17}
\cmidrule(lr){18-20}

&
& Fai. & Rel. & Fac.
& Fai. & Rel. & Fac.
& Fai. & Rel. & Fac.
& Fai. & Rel. & Fac.
& Fai. & Rel. & Fac.
& Fai. & Rel. & Fac. \\

\midrule

LLM-only
& IP
& N/A & 0.97 & N/A
& N/A & 0.96 & N/A
& N/A & 0.97 & N/A
& N/A & 0.96 & N/A
& N/A & 0.96 & N/A
& N/A & 0.98 & N/A \\

\midrule

Vanilla-RAG
& Vanilla
& 0.70 & 0.76 & 0.69
& 0.83 & 0.91 & 0.83
& 0.78 & 0.67 & 0.78
& 0.80 & 0.65 & 0.78
& 0.76 & 0.87 & 0.75
& 0.81 & 0.73 & 0.79 \\

\midrule

\multirow{3}{*}{Spatial-RAG}

& A
& 0.83 & 0.81 & 0.77
& 0.84 & 0.73 & 0.81
& 0.70 & 0.28 & 0.63
& 0.81 & 0.57 & 0.77
& 0.81 & 0.61 & 0.74
& 0.84 & 0.59 & 0.78 \\

& B
& 0.84 & 0.80 & \textbf{0.78}
& 0.84 & 0.75 & 0.79
& 0.68 & 0.28 & 0.63
& 0.83 & 0.59 & 0.77
& \textbf{0.84} & \textbf{0.67} & \textbf{0.78}
& \textbf{0.85} & 0.65 & 0.80 \\

& C
& \textbf{0.85} & \textbf{0.84} & \textbf{0.78}
& \textbf{0.88} & \textbf{0.79} & \textbf{0.84}
& \textbf{0.72} & \textbf{0.35} & \textbf{0.68}
& \textbf{0.87} & \textbf{0.69} & \textbf{0.83}
& 0.80 & 0.61 & 0.76
& 0.84 & \textbf{0.73} & \textbf{0.81} \\

\midrule

\multirow{3}{*}{Temporal-RAG}

& A
& 0.70 & 0.68 & 0.62
& 0.68 & 0.41 & 0.62
& 0.78 & 0.59 & 0.63
& 0.69 & 0.29 & 0.61
& 0.73 & 0.56 & 0.64
& 0.64 & 0.28 & 0.58 \\

& B
& \textbf{0.73} & 0.72 & 0.66
& \textbf{0.75} & 0.59 & 0.68
& 0.78 & 0.69 & 0.67
& 0.70 & 0.41 & 0.62
& 0.72 & 0.52 & 0.67
& \textbf{0.68} & 0.38 & 0.62 \\

& C
& \textbf{0.73} & \textbf{0.77} & \textbf{0.70}
& \textbf{0.75} & \textbf{0.65} & \textbf{0.72}
& \textbf{0.80} & \textbf{0.78} & \textbf{0.74}
& \textbf{0.73} & \textbf{0.49} & \textbf{0.68}
& \textbf{0.74} & \textbf{0.67} & \textbf{0.71}
& 0.65 & \textbf{0.47} & \textbf{0.66} \\

\midrule

\multirow{3}{*}{ST-RAG}

& A
& 0.81 & 0.85 & 0.76
& 0.83 & 0.77 & 0.80
& 0.75 & 0.47 & 0.72
& 0.75 & 0.52 & 0.72
& 0.77 & 0.66 & 0.73
& 0.73 & 0.55 & 0.70 \\

& B
& 0.78 & 0.85 & 0.75
& 0.81 & 0.81 & 0.77
& 0.76 & 0.54 & 0.74
& 0.77 & 0.54 & 0.74
& 0.80 & 0.73 & 0.77
& 0.71 & 0.59 & 0.70 \\

& C
& \textbf{0.83} & \textbf{0.89} & \textbf{0.81}
& \textbf{0.87} & \textbf{0.87} & \textbf{0.85}
& \textbf{0.80} & \textbf{0.61} & \textbf{0.77}
& \textbf{0.82} & \textbf{0.64} & \textbf{0.80}
& \textbf{0.86} & \textbf{0.76} & \textbf{0.82}
& \textbf{0.79} & \textbf{0.69} & \textbf{0.76} \\

\bottomrule
\end{tabular}

}

\caption{
Response generation quality on the \textbf{Hurricane} subset across different diagnostic weighting settings and base LLMs. Fai., Rel., and Fac. denote \textit{Faithfulness}, \textit{Relevance}, and \textit{Factuality}. 
} 

\label{tab:hurricane-all-in-one}
\end{table*}
\begin{table*}[t]
\centering
\setlength{\tabcolsep}{1.8pt} 
\renewcommand{\arraystretch}{0.8}
\tiny
\resizebox{\textwidth}{!}{%

\begin{tabular}{ll|ccc|ccc|ccc|ccc|ccc|ccc}
\toprule

\multirow{2}{*}{Method} &
\multirow{2}{*}{Setting} &

\multicolumn{3}{c|}{L3.1-8B} &
\multicolumn{3}{c|}{L4-17B} &
\multicolumn{3}{c|}{Qwen-7B} &
\multicolumn{3}{c|}{Qwen-32B} &
\multicolumn{3}{c|}{Ministral-8B} &
\multicolumn{3}{c}{Mistral-24B} \\

\cmidrule(lr){3-5}
\cmidrule(lr){6-8}
\cmidrule(lr){9-11}
\cmidrule(lr){12-14}
\cmidrule(lr){15-17}
\cmidrule(lr){18-20}

&
& Fai. & Rel. & Fac.
& Fai. & Rel. & Fac.
& Fai. & Rel. & Fac.
& Fai. & Rel. & Fac.
& Fai. & Rel. & Fac.
& Fai. & Rel. & Fac. \\

\midrule

LLM-only
& IP
& N/A & 0.96 & N/A
& N/A & 0.97 & N/A
& N/A & 0.97 & N/A
& N/A & 0.97 & N/A
& N/A & 0.97 & N/A
& N/A & 0.97 & N/A \\

\midrule

Vanilla-RAG
& Vanilla
& 0.85 & 0.91 & 0.84
& 0.92 & 0.97 & 0.92
& 0.90 & 0.96 & 0.88
& 0.92 & 0.86 & 0.91
& 0.89 & 0.95 & 0.89
& 0.90 & 0.90 & 0.89 \\

\midrule

\multirow{3}{*}{Spatial-RAG}

& A
& 0.87 & 0.88 & 0.86
& 0.90 & 0.88 & 0.89
& 0.77 & 0.45 & 0.69
& 0.89 & 0.75 & 0.84
& 0.86 & 0.83 & 0.83
& \textbf{0.91} & 0.82 & 0.87 \\

& B
& \textbf{0.89} & \textbf{0.91} & \textbf{0.88}
& 0.89 & 0.90 & 0.88
& 0.76 & 0.49 & 0.71
& 0.89 & 0.79 & 0.86
& 0.86 & 0.85 & 0.83
& 0.90 & 0.85 & \textbf{0.89} \\

& C
& 0.88 & 0.90 & 0.87
& \textbf{0.90} & \textbf{0.91} & \textbf{0.90}
& \textbf{0.79} & \textbf{0.64} & \textbf{0.73}
& \textbf{0.91} & \textbf{0.82} & \textbf{0.88}
& \textbf{0.87} & \textbf{0.86} & \textbf{0.85}
& 0.90 & \textbf{0.87} & 0.88 \\

\midrule

\multirow{3}{*}{Temporal-RAG}

& A
& 0.77 & 0.77 & 0.75
& 0.79 & 0.66 & 0.74
& 0.82 & 0.69 & 0.71
& 0.78 & 0.40 & 0.68
& \textbf{0.81} & 0.69 & 0.75
& 0.74 & 0.42 & 0.65 \\

& B
& 0.78 & 0.78 & 0.76
& 0.81 & 0.73 & 0.77
& 0.82 & 0.73 & 0.71
& \textbf{0.82} & 0.49 & 0.71
& \textbf{0.81} & 0.75 & 0.77
& \textbf{0.77} & 0.49 & 0.69 \\

& C
& \textbf{0.79} & \textbf{0.82} & \textbf{0.78}
& \textbf{0.82} & \textbf{0.79} & \textbf{0.80}
& \textbf{0.83} & \textbf{0.78} & \textbf{0.74}
& \textbf{0.82} & \textbf{0.55} & \textbf{0.75}
& \textbf{0.81} & \textbf{0.81} & \textbf{0.79}
& \textbf{0.77} & \textbf{0.57} & \textbf{0.72} \\

\midrule

\multirow{3}{*}{ST-RAG}

& A
& 0.80 & 0.82 & 0.78
& 0.85 & 0.85 & 0.83
& 0.81 & 0.67 & 0.72
& 0.81 & 0.59 & 0.79
& 0.83 & 0.79 & 0.77
& 0.78 & 0.63 & 0.74 \\

& B
& 0.83 & 0.88 & 0.83
& 0.86 & 0.87 & 0.86
& \textbf{0.84} & \textbf{0.78} & 0.77
& 0.87 & 0.67 & 0.82
& 0.85 & 0.84 & 0.83
& 0.80 & 0.70 & 0.77 \\

& C
& \textbf{0.85} & \textbf{0.89} & \textbf{0.85}
& \textbf{0.90} & \textbf{0.92} & \textbf{0.89}
& 0.83 & 0.76 & \textbf{0.78}
& \textbf{0.90} & \textbf{0.78} & \textbf{0.87}
& \textbf{0.86} & \textbf{0.87} & \textbf{0.84}
& \textbf{0.83} & \textbf{0.80} & \textbf{0.82} \\

\bottomrule
\end{tabular}

}

\caption{
Response generation quality on the \textbf{Wildfire} subset across different diagnostic weighting settings and base LLMs. Fai., Rel., and Fac. denote \textit{Faithfulness}, \textit{Relevance}, and \textit{Factuality}. 
}

\label{tab:wildfire-all-in-one}
\end{table*}
\begin{table*}[t]
\centering
\setlength{\tabcolsep}{1.8pt} 
\renewcommand{\arraystretch}{0.8}
\tiny

\resizebox{\textwidth}{!}{%

\begin{tabular}{ll|ccc|ccc|ccc|ccc|ccc|ccc}
\toprule

\multirow{2}{*}{Method} &
\multirow{2}{*}{Setting} &

\multicolumn{3}{c|}{L3.1-8B} &
\multicolumn{3}{c|}{L4-17B} &
\multicolumn{3}{c|}{Qwen-7B} &
\multicolumn{3}{c|}{Qwen-32B} &
\multicolumn{3}{c|}{Ministral-8B} &
\multicolumn{3}{c}{Mistral-24B} \\

\cmidrule(lr){3-5}
\cmidrule(lr){6-8}
\cmidrule(lr){9-11}
\cmidrule(lr){12-14}
\cmidrule(lr){15-17}
\cmidrule(lr){18-20}

&
& Fai. & Rel. & Fac.
& Fai. & Rel. & Fac.
& Fai. & Rel. & Fac.
& Fai. & Rel. & Fac.
& Fai. & Rel. & Fac.
& Fai. & Rel. & Fac. \\

\midrule

LLM-only
& IP
& N/A & 0.96 & N/A
& N/A & 0.99 & N/A
& N/A & 0.98 & N/A
& N/A & 0.98 & N/A
& N/A & 0.97 & N/A
& N/A & 0.98 & N/A \\

\midrule

Vanilla-RAG
& Vanilla
& 0.80 & 0.88 & 0.79
& 0.92 & 0.91 & 0.96
& 0.87 & 0.84 & 0.87
& 0.85 & 0.77 & 0.85
& 0.89 & 0.95 & 0.89
& 0.89 & 0.88 & 0.88 \\

\midrule

\multirow{3}{*}{Spatial-RAG}

& A
& 0.85 & 0.84 & 0.82
& 0.88 & 0.86 & 0.80
& 0.73 & 0.41 & 0.70
& 0.86 & 0.66 & 0.82
& 0.85 & 0.68 & 0.79
& 0.86 & 0.75 & 0.81 \\

& B
& 0.89 & 0.88 & 0.86
& 0.89 & 0.86 & \textbf{0.86}
& \textbf{0.77} & 0.47 & 0.73
& 0.88 & 0.73 & 0.85
& \textbf{0.88} & 0.77 & \textbf{0.84}
& \textbf{0.90} & 0.80 & \textbf{0.86} \\

& C
& \textbf{0.90} & \textbf{0.89} & \textbf{0.88}
& \textbf{0.93} & \textbf{0.91} & \textbf{0.86}
& \textbf{0.77} & \textbf{0.50} & \textbf{0.74}
& \textbf{0.90} & \textbf{0.78} & \textbf{0.88}
& \textbf{0.88} & \textbf{0.79} & \textbf{0.84}
& 0.89 & \textbf{0.82} & 0.85 \\

\midrule

\multirow{3}{*}{Temporal-RAG}

& A
& 0.73 & 0.73 & 0.70
& 0.78 & 0.67 & 0.73
& 0.81 & 0.68 & 0.71
& 0.72 & 0.41 & 0.67
& 0.77 & 0.68 & 0.71
& 0.69 & 0.40 & 0.66 \\

& B
& 0.76 & 0.77 & 0.72
& 0.78 & 0.70 & \textbf{0.75}
& \textbf{0.82} & 0.71 & 0.71
& 0.74 & 0.45 & 0.70
& \textbf{0.78} & 0.73 & 0.73
& \textbf{0.70} & 0.47 & \textbf{0.68} \\

& C
& \textbf{0.79} & \textbf{0.80} & \textbf{0.76}
& \textbf{0.81} & \textbf{0.78} & \textbf{0.75}
& 0.79 & \textbf{0.75} & \textbf{0.73}
& \textbf{0.78} & \textbf{0.55} & \textbf{0.75}
& \textbf{0.78} & \textbf{0.80} & \textbf{0.76}
& 0.69 & \textbf{0.54} & \textbf{0.68} \\

\midrule

\multirow{3}{*}{ST-RAG}

& A
& 0.85 & 0.88 & 0.83
& 0.91 & 0.89 & 0.86
& 0.82 & 0.65 & 0.79
& 0.88 & 0.78 & 0.85
& 0.88 & 0.80 & 0.84
& 0.81 & 0.70 & 0.78 \\

& B
& \textbf{0.89} & 0.91 & \textbf{0.86}
& \textbf{0.92} & 0.88 & 0.91
& \textbf{0.85} & 0.69 & \textbf{0.83}
& 0.90 & 0.77 & 0.88
& \textbf{0.91} & \textbf{0.84} & \textbf{0.87}
& 0.84 & 0.75 & 0.83 \\

& C
& 0.88 & \textbf{0.94} & 0.84
& 0.91 & \textbf{0.90} & \textbf{0.93}
& \textbf{0.85} & \textbf{0.72} & \textbf{0.83}
& \textbf{0.92} & \textbf{0.84} & \textbf{0.89}
& 0.90 & 0.83 & \textbf{0.87}
& \textbf{0.86} & \textbf{0.83} & \textbf{0.85} \\

\bottomrule
\end{tabular}

}

\caption{
Response generation quality on the \textbf{Floods} subset across different diagnostic weighting settings and base LLMs. Fai., Rel., and Fac. denote \textit{Faithfulness}, \textit{Relevance}, and \textit{Factuality}. 
}

\label{tab:flood-all-in-one}
\end{table*}

Using the ST-Crisis dataset covering disaster scenarios of wildfires, hurricanes, and floods, we evaluate state-of-the-art RAG-based LLM systems on their ability to generate crisis responses that incorporate relevant situational information. The diagnostic RAG baselines include:
(1) \textbf{Vanilla-RAG} ranks evidence using semantic similarity between the query and SA posts, serving as a standard text-based QA baseline~\cite{NEURIPS2020_6b493230}.
(2) \textbf{Temporal-RAG} combines semantic similarity with temporal relevance, prioritizing SA posts whose timestamps are close to the specified or implied query time~\cite{piryani2025s}.
(3) \textbf{Spatial-RAG} combines semantic similarity with spatial relevance, prioritizing SA posts geographically close to the query area~\cite{yu2025spatial}. This allows us to assess whether spatial constraints improve the practical usability of retrieved crisis evidence.
(4) \textbf{Spatiotemporal-RAG (ST-RAG)} jointly incorporates semantic, spatial, and temporal signals, enabling analysis of the combined effect of spatiotemporal constraints on evidence ranking.

We evaluate model performance through a two-layer evaluation. Given CN queries, we first examine whether RAG systems can retrieve relevant SA posts that also satisfy the required spatial and temporal constraints. We then assess whether the generated responses effectively synthesize the retrieved evidence and accurately represent the corresponding spatiotemporal relationships. This lets us analyze how systems use different reasoning signals, rather than simply evaluating outputs. 

\noindent\textbf{Evaluation of Evidence Retrieval} requires the system to retrieve SA posts relevant to a given CN query. The ground truth has been established by pairing CN queries with corresponding SA posts during the construction of ST-Crisis. 
The retrieval quality is measured using standard IR metrics: \textit{Precision@k}, \textit{Recall@k}, and \textit{F1@k}\cite{schutze2008introduction}. To evaluate spatiotemporal alignment, we further report \textit{Temporal MAE@k} and \textit{Spatial MAE@k}, measuring the average temporal deviation and geographic distance between the query and the top-$k$ retrieved SA posts~\cite{han2025dataset}.

\noindent\textbf{Quality of Response Generation} evaluates whether a system can generate informative and evidence-grounded responses to CN queries while maintaining spatiotemporal accuracy.
We assess generated answers along four dimensions: \textit{Faithfulness}, \textit{Relevance}, \textit{Factuality}, and \textit{Spatiotemporal Correctness (ST-Corr)}. \textit{Faithfulness} measures support from retrieved SA posts and penalizes unsupported or contradictory claims~\cite{dziri2023towards}; \textit{Relevance} measures alignment with the CN query~\cite{adlakha2024evaluating}; \textit{Factuality} checks consistency of factual details such as time, location, entities, and recency with retrieved evidence~\cite{10.1145/3641289}; and \textit{ST-Corr} measures adherence to the spatial and temporal constraints implied by the query and supported by the SA posts.
We use gpt-4o-mini\footnote{https://platform.openai.com} as an LLM judge~\cite{NEURIPS2023_91f18a12, adlakha2024evaluating} to score \textit{Faithfulness}, \textit{Relevance}, and \textit{Factuality}. \textit{ST-Corr} is evaluated by human annotators. To validate the automated evaluation, human annotators additionally review a subset of LLM-judged outputs. Annotation details, evaluation prompts, and validation results are provided in Appendices~\ref{app:gpt-eva} and~\ref{app:st-corr}.

Note that ST-Crisis does not provide a single reference answer for each query as a gold standard. Instead, we evaluate response quality by assessing multiple dimensions of the generated responses. This evaluation design allows us to disentangle the effects of different signals on model performance and examine how well models synthesize information from diverse evidence sources. 

\section{Experiments and Results}
This section presents the experiment setup details and the evaluation results. The objective is primarily to isolate and analyze the role of semantic, spatial, and temporal signals in response generation under controlled conditions.

\subsection{Experiment Setup}
\label{sec:exp-setup}
We evaluate six widely used LLMs that are well-suited for instruction-following and conversational tasks~\cite{li2024syntheticdataalmostscratch, zheng2024balancing} from three model families:
Llama (Llama-3.1–8B Instruct \footnote{https://huggingface.co/meta-llama/Llama-3.1-8B-Instruct} and Llama-4-Scout-17B-16E-Instruct \footnote{https://huggingface.co/meta-llama/Llama-4-Scout-17B-16E-Instruct}), Mistral (Ministral-8B-Instruct-2410 \footnote{https://huggingface.co/mistralai/Ministral-8B-Instruct-2410} and Mistral-Small-3.2-24B-Instruct-2506 \footnote{https://huggingface.co/mistralai/Mistral-Small-3.2-24B-Instruct-2506}),
and Qwen (Qwen2.5–7B-Instruct \footnote{https://huggingface.co/Qwen/Qwen2.5-7B-Instruct} and Qwen2.5–32B-Instruct \footnote{https://huggingface.co/Qwen/Qwen2.5-32B-Instruct}). All models used the same generation configuration for fair comparison, with nucleus sampling (temperature = 0.6, top-p = 0.9, top-k = 50) and a generated token count ranging from 120–400 per query. All prompts are documented in Appendix \ref{app:RAG-prompts}.

We compare the evaluated systems against an Instruction Prompting (IP) baseline, a non-retrieval configuration in which the LLM receives only the user’s question and general response instructions, without any external contextual information. This comparison helps isolate the contribution of situational information to crisis response generation.

In the retrieval phase of ST-RAG, candidate documents are ranked using a weighted combination of semantic, spatial, and temporal relevance. Spatial-RAG ranks documents based on semantic and spatial relevance, while Temporal-RAG uses semantic and temporal relevance.
We evaluate three weighting settings that vary the semantic similarity weight from 0.5 to 0.7, treating spatial and temporal signals as complementary to semantic retrieval~\cite{amur2023short}. In Settings \textbf{A}, \textbf{B}, and \textbf{C}, the semantic weights are 0.5, 0.6, and 0.7, respectively. The remaining weight is assigned to the corresponding spatial or temporal signal in Spatial-RAG and Temporal-RAG, and split equally between spatial and temporal signals in ST-RAG. Detailed configurations and implementation details are provided in Appendices~\ref{appendix: Diagnostic Evaluation Configurations} and~\ref{Implementation Details}.



\subsection{Results and Analysis}

We evaluate baseline and RAG models on the ST-Crisis dataset for evidence retrieval and response generation tasks.

\noindent\textbf{Retrieval Performance and Spatiotemporal Alignment} 
Table~\ref{tab:retrieval-all-scenarios} reports evidence retrieval performance across baselines. Vanilla-RAG performs poorly across settings, with low \textit{Precision} (0.29--0.36), \textit{Recall} (0.09--0.21), and \textit{F1} (0.10--0.17), as well as weak spatial and temporal alignment (\textit{Spatial MAE}: 27.02--29.63 km; \textit{Temporal MAE}: 35.55--41.98 hours), suggesting that semantic similarity alone is insufficient for crisis evidence grounding.

Adding a single spatiotemporal signal yields selective gains. Spatial-RAG improves spatial alignment, reducing \textit{Spatial MAE} to 17--20 km and slightly improving \textit{F1}, but leaves \textit{Temporal MAE} high. Temporal-RAG substantially lowers \textit{Temporal MAE} to about 6--24 hours, but maintains limited retrieval quality and weak spatial alignment. In contrast, ST-RAG jointly improves retrieval effectiveness and balances spatial and temporal alignment across scenarios. The strongest result appears in the Floods scenario under Setting C, where ST-RAG achieves \textit{Precision}=0.79, \textit{Recall}=0.35, and \textit{F1}=0.43, with \textit{Spatial MAE}=23.64 km and \textit{Temporal MAE}=29.47 hours. Overall, Setting C provides the best retrieval effectiveness while maintaining acceptable spatiotemporal alignment.

We further compare with traditional humanitarian information extraction systems. Traditional humanitarian information extraction methods typically focus on information retrieval, filtering, and structured extraction pipelines  \cite{10.1145/2567948.2577034, olteanu2014crisislex, nguyen2017damage, mouzannar2018damage, mccreadie2019trec, alam2021humaid, rsuwaileh2023idrisire}. These approaches commonly employ lexical retrieval techniques such as BM25 or keyword matching, followed by filtering strategies based on category matching or named entity recognition. 
As shown in Table \ref{tab:traditional_IE_method}, traditional retrieval methods achieve relatively limited recall and F1 scores, and exhibit substantially larger spatial and temporal alignment errors. In contrast, LLM-based systems under RAG configurations (Table \ref{tab:retrieval-all-scenarios}) demonstrate markedly stronger retrieval quality and significantly improved spatiotemporal alignment. 

\begin{figure}[t]
    \centering
    \includegraphics[width=\columnwidth]{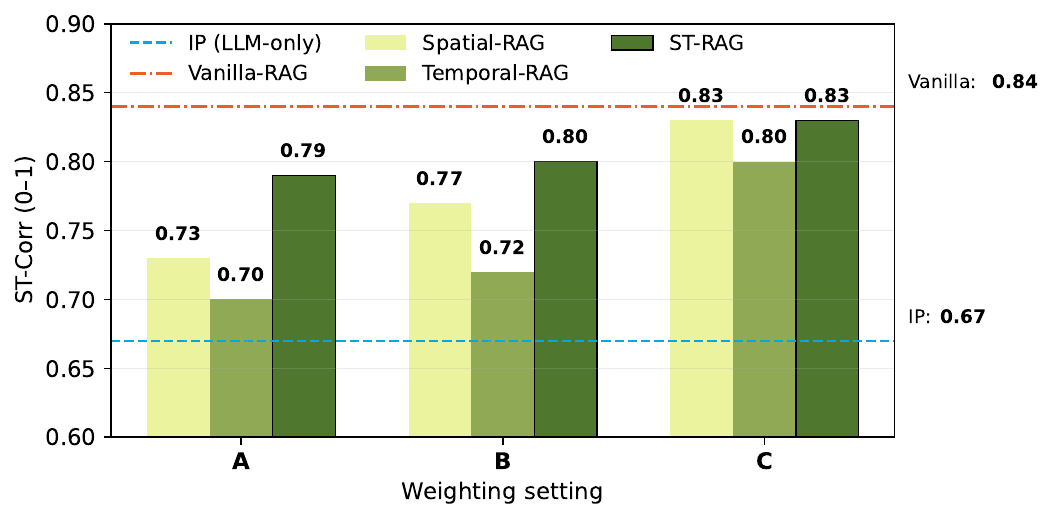}
    \caption{Evaluation results of \textit{ST-Corr}.}

    \label{fig:stcorr}
\end{figure}

\noindent\textbf{Response Generation Quality}
Tables~\ref{tab:hurricane-all-in-one},~\ref{tab:wildfire-all-in-one}, and ~\ref{tab:flood-all-in-one} report response quality across crisis scenarios; automated scores are validated by human annotators with high agreement (Appendix~\ref{app:gpt-eva}). In the LLM-only setting, models achieve high \textit{Relevance} (0.96--0.99), but \textit{Faithfulness} and \textit{Factuality} cannot be assessed without supporting evidence, indicating limited grounding.

RAG-based methods improve grounding by incorporating retrieved evidence. Vanilla-RAG yields strong overall scores but may retrieve evidence that is spatially or temporally misaligned. Spatial-RAG and Temporal-RAG show complementary effects: Spatial-RAG often improves \textit{Relevance}, while Temporal-RAG improves temporal consistency but may reduce evidence coverage. ST-RAG provides the most balanced performance across metrics and scenarios, with especially strong results in the Floods setting under Setting C, e.g., \textit{Faithfulness}=0.88, \textit{Relevance}=0.94, and \textit{Factuality}=0.84 for \texttt{Llama-3.1--8B}.     

We further evaluate \textit{ST-Corr} using outputs from \texttt{Llama-3.1-8B-Instruct} on the Wildfire dataset due to annotation costs (Figure~\ref{fig:stcorr}), with high inter-annotator agreement (Table~\ref{tab:st-correctness}). \textit{ST-Corr} improves from 0.67 in the LLM-only setting to 0.84 with Vanilla-RAG, while ST-RAG achieves competitive scores of 0.79–0.83 across weighting settings. Increasing the semantic weight generally improves ST-Corr, with Setting C (\(\alpha = 0.7, \beta = \gamma = 0.15\)) providing the best balance between semantic relevance and spatiotemporal grounding. Overall, these results suggest that evidence retrieval improves grounding, and joint spatiotemporal integration offers a more balanced trade-off between response quality and spatiotemporal correctness.

\noindent \textbf{Impact of Model Scale on Performance}
Larger models generally achieve stronger performance under retrieval-grounded settings. For example, on the Floods subset (Table~\ref{tab:flood-all-in-one}), \texttt{Llama-4-17B} under Vanilla-RAG achieves higher \textit{Faithfulness}/\textit{Factuality} (0.92/0.96) than \texttt{Llama-3.1-8B} (0.80/0.79). However, improvements from ST-RAG are often more substantial than scaling alone. In the Hurricane subset, \texttt{Llama-3.1-8B} with ST-RAG-C achieves 0.83/0.89/0.81 (\textit{Faithfulness}/\textit{Relevance}/\textit{Factuality}), outperforming the larger \texttt{Qwen-32B} under Vanilla-RAG (0.80/0.65/0.78). These results suggest that explicit spatiotemporal grounding contributes more substantially to crisis reasoning performance than model scale alone.

\section{Conclusion}
We introduce ST-Crisis, a benchmark that enriches situational-awareness posts with spatiotemporal constraints and synthesizes crisis-need queries. In addition, we propose a diagnostic RAG-based framework for evaluating evidence retrieval and response generation. Experiments show that semantic retrieval alone is insufficient for crisis information needs, while  spatiotemporal grounding improves evidence grounding and response reliability. Overall, ST-Crisis offers a diagnostic testbed for systematically evaluating spatiotemporal reasoning in LLM-based crisis communication systems.

\section*{Limitations} 
The study has several limitations. First, the current dataset covers only a limited set of crisis scenarios, and therefore does not fully reflect the diversity of different types of disasters and social contexts.
Second, the data enrichment process relies on predefined spatiotemporal parameters to balance feasibility, evaluation consistency, and privacy protection. For example, the 2 km coordinate perturbation radius is a privacy-preserving design choice rather than a universally optimal setting. In practice, this radius should be adapted based on population density, resource distribution, and operational requirements. 
Third,  our temporal setting is simplified and uses fixed urgency assumptions for different needs. In practice, crisis urgency can change dynamically as conditions evolve, and needs such as food, water, or shelter may shift in priority over time. Modeling such dynamics would require additional external signals for event tracking and urgency estimation, which we leave as an important direction for future work.
Another limitation is LLM knowledge cutoff. Crisis information changes rapidly, and models' internal knowledge may be outdated. Therefore, our framework uses the LLM-only setting only as a negative control, while RAG-based settings ground responses in retrieved situational awareness evidence. In real-world deployment, the retrieval corpus should be continuously updated with incoming crisis reports to reduce knowledge-cutoff risks. 

In the future, this evaluation framework could be extended to agent-based architectures, where agents assume different reasoning roles, such as tracking event evolution over time, checking the spatial consistency of evidence, or coordinating retrieval strategies based on different types of crisis needs. Furthermore, extending the framework to other types of disasters, integrating multimodal data, and developing adaptive spatiotemporal reasoning mechanisms will be important directions for building more reliable decision support systems in practice.





\section*{Acknowledgments}

\bibliography{custom}
\clearpage
\appendix

\clearpage
\appendix

\section{SA Data Enrichment}
\label{Appendix: Dataset Construction: SA Data Enrichment}
This appendix provides implementation details for the SA data enrichment process.




\subsection{Spatial Data Enrichment}

\subsubsection{Spatial Hotspots List}
\label{app:spatial-hotspots}

We compiled manually curated spatial hotspot lists corresponding to geographic locations directly affected across three crisis contexts: Hurricane, Wildfire, and Flood.
The list is intentionally restricted to locations that were repeatedly
mentioned in situational awareness (SA) posts or played a central role
in evacuation, sheltering, or emergency response.
\begin{table*}[h]
\centering
\small
\begin{tabular}{l l l l r r}
\toprule
\textbf{Name} & \textbf{Type}  & \textbf{Region} & \textbf{Lat.} & \textbf{Lon.} \\
\midrule

Houston & City& Houston Metro & 29.7604 & -95.3698 \\
Harris County & County& Houston Metro & 29.7752 & -95.3103 \\
Cypress & City& Houston Metro & 29.9691 & -95.6972 \\
Sugar Land & City& Houston Metro & 29.6197 & -95.6349 \\
Missouri City & City& Houston Metro & 29.6186 & -95.5377 \\
Channelview & City& Houston Metro & 29.7761 & -95.1147 \\
Crosby & City& Houston Metro & 29.9113 & -95.0622 \\
George R Brown Convention Center & Facility& Houston Metro & 29.7520 & -95.3579 \\
City Hall Courtyard & Facility& Houston Metro & 29.7600 & -95.3694 \\
Gulf Healthcare Center & Facility& Houston Metro & 29.7376 & -95.4470 \\

\midrule

Rockport & City& Coastal Texas & 28.0206 & -97.0544 \\
Corpus Christi & City& Coastal Texas & 27.8006 & -97.3964 \\
Port Aransas & City& Coastal Texas & 27.8339 & -97.0611 \\
Port Lavaca & City& Coastal Texas & 28.6150 & -96.6261 \\
Aransas County & County& Coastal Texas & 28.0860 & -96.9978 \\
Victoria & City& Coastal Texas & 28.8053 & -97.0036 \\
Coastal Bend & Region& Coastal Texas & 27.9000 & -97.2000 \\

\midrule

Beaumont & City& East Texas & 30.0802 & -94.1266 \\
Port Arthur & City& East Texas & 29.8849 & -93.9399 \\
Orange & City& East Texas & 30.0929 & -93.7366 \\
Jefferson County & County& East Texas & 29.8350 & -94.2100 \\

\midrule

Austin & City& Inland Texas & 30.2672 & -97.7431 \\
Dallas & City& Inland Texas & 32.7767 & -96.7970 \\
Brazoria County & County& Inland Texas & 29.1678 & -95.4343 \\
Wharton County & County& Inland Texas & 29.3111 & -96.1027 \\
Dayton & City& Inland Texas & 30.0466 & -94.8852 \\
College Station & City& Inland Texas & 30.6279 & -96.3344 \\
Sour Lake & City& Inland Texas & 30.1405 & -94.4010 \\
Lumberton & City& Inland Texas & 30.2658 & -94.1991 \\

\bottomrule
\end{tabular}

\caption{Curated hurricane-related spatial hotspots used for hierarchical location assignment in ST-Crisis. 
Hotspots cover urban, coastal, inland flooding, evacuation, and emergency-response regions associated with Hurricane Harvey. 
Coordinates represent canonical geographic reference points.}

\label{tab:hurricane-hotspots}
\end{table*}
\begin{table*}[h]
\centering
\small
\begin{tabular}{l l l l r r}
\toprule
\textbf{Name} & \textbf{Type} & \textbf{Fire} & \textbf{Region} & \textbf{Lat.} & \textbf{Lon.} \\
\midrule
Butte County & County & Camp & NorCal & 39.6519 & -121.5900 \\
Paradise & City & Camp & NorCal & 39.7596 & -121.6219 \\
Chico & City & Camp & NorCal & 39.7285 & -121.8375 \\
Magalia & City & Camp & NorCal & 39.8121 & -121.5783 \\
Enloe Medical Center (Chico) & Facility & Camp & NorCal & 39.7424 & -121.8502 \\
Silver Dollar Fairgrounds (Chico) & Facility & Camp & NorCal & 39.7174 & -121.8114 \\
\midrule
Los Angeles County & County & Woolsey & SoCal & 34.3155 & -118.2097 \\
Ventura County & County & Woolsey & SoCal & 34.4458 & -119.0780 \\
Malibu & City & Woolsey & SoCal & 34.0356 & -118.6894 \\
Agoura Hills & City & Woolsey & SoCal & 34.1482 & -118.7655 \\
Thousand Oaks & City & Woolsey & SoCal & 34.1706 & -118.8376 \\
Camarillo & City & Hill & SoCal & 34.2176 & -119.0384 \\
Pepperdine University (Malibu) & Facility & Woolsey & SoCal & 34.0430 & -118.7093 \\
\midrule
Solano County & County & Nurse & NorCal & 38.2219 & -121.9164 \\
Vacaville & City & Nurse & NorCal & 38.3566 & -121.9877 \\
\bottomrule
\end{tabular}
\caption{Curated spatial hotspots used for location assignment in ST-Crisis.
Coordinates represent canonical reference points for each geographical unit.}
\label{tab:hotspots}
\end{table*}

\begin{table*}[!t]
\centering
\scriptsize
\renewcommand{\arraystretch}{0.90}
\setlength{\tabcolsep}{4pt}

\begin{tabular}{l l l r r}
\toprule
\textbf{Name} & \textbf{Type} & \textbf{Region} & \textbf{Lat.} & \textbf{Lon.} \\
\midrule

Omaha & City & Eastern Nebraska & 41.2565 & -95.9345 \\
Bellevue & City & Eastern Nebraska & 41.1553 & -95.8947 \\
Valley & City & Eastern Nebraska & 41.3133 & -96.3497 \\
Waterloo & City & Eastern Nebraska & 41.2853 & -96.2742 \\
Offutt Air Force Base & Facility & Eastern Nebraska & 41.1183 & -95.9127 \\
Elkhorn & City & Eastern Nebraska & 41.2833 & -96.2400 \\
Plattsmouth & City & Eastern Nebraska & 41.0122 & -95.8794 \\
Nebraska City & City & Eastern Nebraska & 40.6783 & -95.8597 \\
Papillion & City & Eastern Nebraska & 41.1536 & -96.0422 \\
Gretna & City & Eastern Nebraska & 41.1400 & -96.2394 \\
Ashland & City & Eastern Nebraska & 41.0422 & -96.3681 \\
Elkhorn Middle School & Facility & Eastern Nebraska & 41.2833 & -96.2300 \\

\midrule
Fremont & City & Fremont Corridor & 41.4333 & -96.4978 \\
North Bend & City & Fremont Corridor & 41.4614 & -96.7811 \\
Schuyler & City & Fremont Corridor & 41.4469 & -97.0595 \\
Snyder & City & Fremont Corridor & 41.7036 & -97.0019 \\
Columbus & City & Fremont Corridor & 41.4297 & -97.3675 \\
Norfolk & City & Fremont Corridor & 42.0278 & -97.4170 \\

\midrule
Grand Island & City & Central Nebraska & 40.9250 & -98.3420 \\
Wood River & City & Central Nebraska & 40.8225 & -98.5981 \\
Gibbon & City & Central Nebraska & 40.7478 & -98.8456 \\
St. Paul & City & Central Nebraska & 41.2133 & -98.4614 \\
Albion & City & Central Nebraska & 41.6897 & -98.0025 \\
Central City & City & Central Nebraska & 41.1136 & -98.0025 \\
Genoa & City & Central Nebraska & 41.4503 & -97.7328 \\
Marysville & City & Central Nebraska & 41.0458 & -96.6548 \\
Lincoln & City & Central Nebraska & 40.8136 & -96.7026 \\
Fairbury & City & Central Nebraska & 40.1367 & -97.1803 \\
Hastings & City & Central Nebraska & 40.5861 & -98.3881 \\
Wood River Community Center & Facility & Central Nebraska & 40.8225 & -98.5981 \\
Lake Wanahoo & Facility & Central Nebraska & 41.2097 & -96.8561 \\

\midrule
Niobrara & City & Northeast Nebraska & 42.7567 & -98.0336 \\
Lynch & City & Northeast Nebraska & 42.8261 & -98.4706 \\
Spencer & City & Northeast Nebraska & 42.8742 & -98.7003 \\
Sioux City & City & Northeast Nebraska & 42.4999 & -96.4003 \\
Scottsbluff & City & Northeast Nebraska & 41.8667 & -103.6672 \\
Boyd County & County & Northeast Nebraska & 42.9236 & -98.7578 \\
Oglala Lakota Nation & Facility & Northeast Nebraska & 43.0317 & -102.5531 \\

\midrule
Council Bluffs & City & Western Iowa & 41.2619 & -95.8608 \\
Hamburg & City & Western Iowa & 40.6069 & -95.6577 \\
Missouri Valley & City & Western Iowa & 41.5583 & -95.8877 \\
Glenwood & City & Western Iowa & 41.0461 & -95.7441 \\

\bottomrule
\end{tabular}

\vspace{2pt}

\caption{
Curated flood-related spatial hotspots used for hierarchical location assignment in ST-Crisis. 
The hotspots cover riverine flooding areas, levee-failure zones, evacuation regions, and emergency-response locations associated with the 2019 U.S. Midwest Floods. Coordinates represent canonical geographic reference points.
}

\label{tab:flood-hotspots}

\end{table*}
Hotspots  organized into multiple geographic levels, including regions, counties, cities, and critical facilities (e.g., hospitals, evacuation centers, and universities). Table~\ref{tab:hurricane-hotspots}, \ref{tab:hotspots}, \ref{tab:flood-hotspots} presents
the list along with their associated wildfire and geographic
coordinates.

\subsubsection{Location Annotation Distribution Before and After Enrichment}
\label{app:before_after_en}

\begin{figure}[t]
    \centering

    \includegraphics[width=\linewidth]{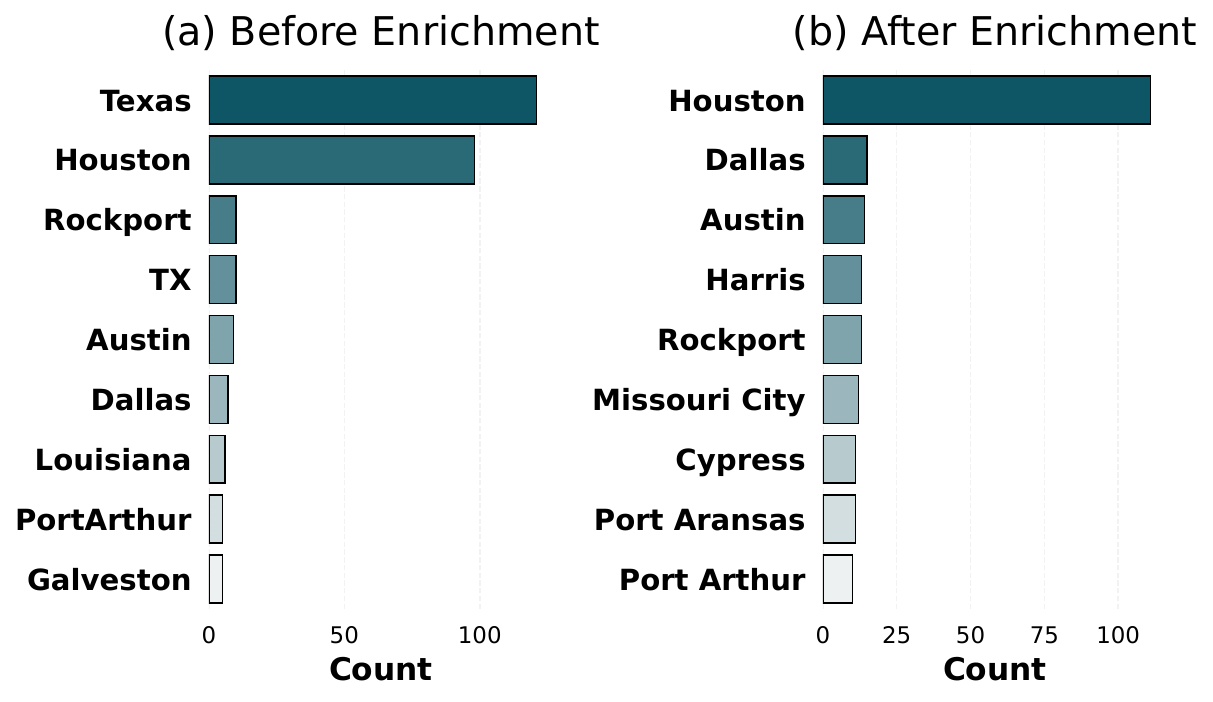}

    \vspace{0.5em}

    \includegraphics[width=\linewidth]{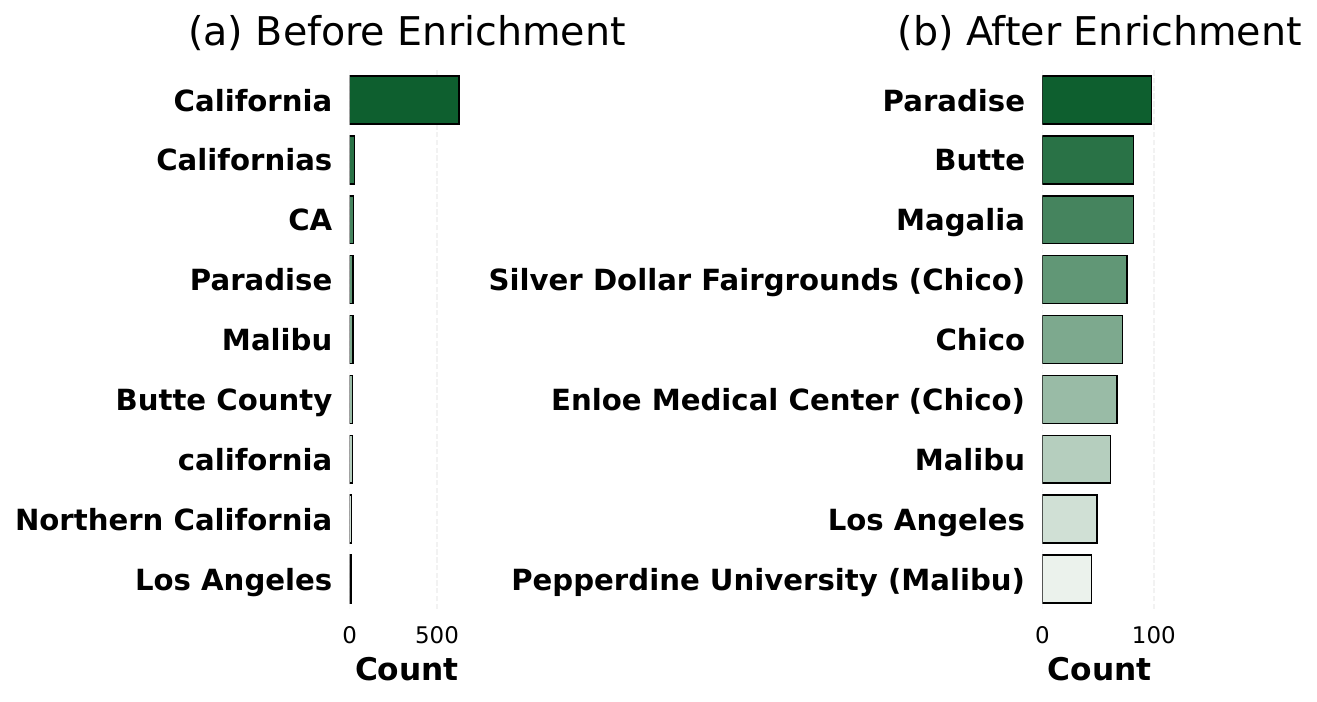}

    \vspace{0.5em}

    \includegraphics[width=\linewidth]{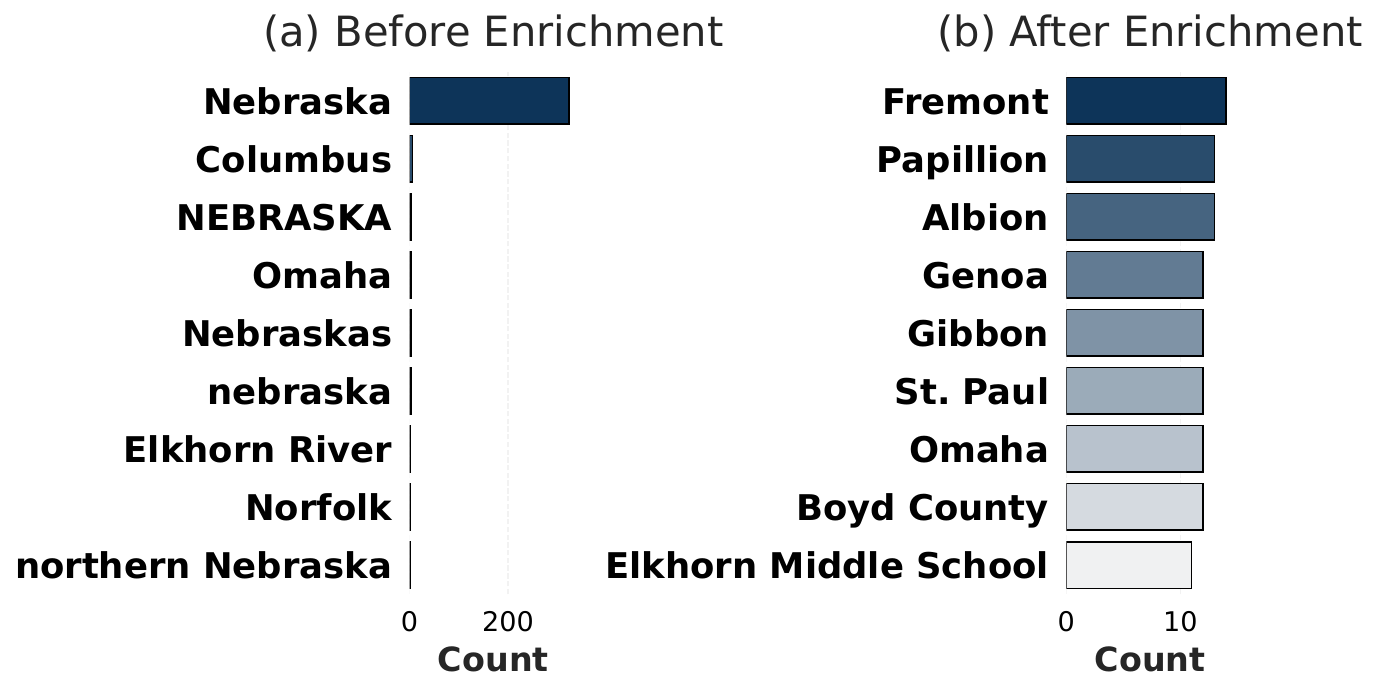}

    \caption{
    Distribution of location annotations before and after spatial enrichment for
    (top) Hurricane Harvey,
    (middle) California Wildfires, and
    (bottom) Midwestern U.S. Floods. 
    }

    \label{fig:hurricane_flood_distribution}
\end{figure}

Figure~\ref{fig:hurricane_flood_distribution} presents the distribution of location annotations before and after spatial enrichment for crisis scenarios. The enrichment process reduces ambiguous geographic mentions and improves alignment with curated spatial hotspots.

\subsubsection{Hierarchical Assignment Rules}
\label{app:hier-assign}

Each SA post is assigned a single canonical hotspot (Appendix \ref{app:spatial-hotspots}) using a
hierarchical, rule-based procedure to ensure deterministic and explainable
location grounding.

\paragraph{Step 1: Canonicalization and region-scope filtering.}
We normalize extracted location strings (e.g., ``CA''$\rightarrow$``California'',
``Butte County''$\rightarrow$``Butte'') and retain only geographical mentions,
including state/region references (California, NorCal/SoCal, Houston Metro, Coastal Texas, Eastern Nebraska) and names matching
the hotspot list.

\paragraph{Step 2: Exact hotspot match (most-specific wins).}
If any mention matches a hotspot name or alias, we directly assign that hotspot.
When multiple hotspots match, we select the most specific one with priority
\textit{facility} $>$ \textit{city} $>$ \textit{county}.

\paragraph{Step 3: Pool-based inference when no hotspot is mentioned.}
If no exact match exists, we infer a candidate pool using explicit cues in the tweet text. For wildfire events, we use explicit fire-name indicators (e.g., Camp/Woolsey/Hill/Nurse) and regional references (NorCal/SoCal). For hurricane events, we rely on regional and metropolitan references (e.g., Houston Metro, Coastal Texas, East Texas). For flood events, we use flood-affected regional cues (e.g., Eastern Nebraska, Western Iowa, Central Nebraska). When no cues are available, the assignment falls back to the full hotspot list.

To support auditability, each assignment records a decision tag indicating whether
it was derived from an exact match, fire-hint routing, regional routing, or a
fallback assignment.

\subsubsection{Coordinate Perturbation for Privacy Protection}
\label{app:coor-pert}

To mitigate the risk of inferring user identities while preserving the characteristics necessary for spatial inference evaluation, we apply random coordinate perturbation to the SA posts after location assignment. Specifically, each post is associated with a validated spatial hotspot, and the final coordinates are generated by applying a random perturbation within a 2 km radius around the representative coordinates of the corresponding hotspot. This radius is chosen to balance privacy protection and spatial fidelity: large enough to avoid revealing the precise location of individuals, but small enough to preserve the relative spatial relationships between queries and evidence, which are central to the diagnostic evaluation framework in this study. We confirm that this level of perturbation does not significantly affect the relative spatial ranking or the interpretation of the spatial alignment metrics used in the experiments.

\subsection{Temporal Information Handling}
\label{app:temp-info}

\begin{figure}[t]
    \centering
    \includegraphics[width=\linewidth]{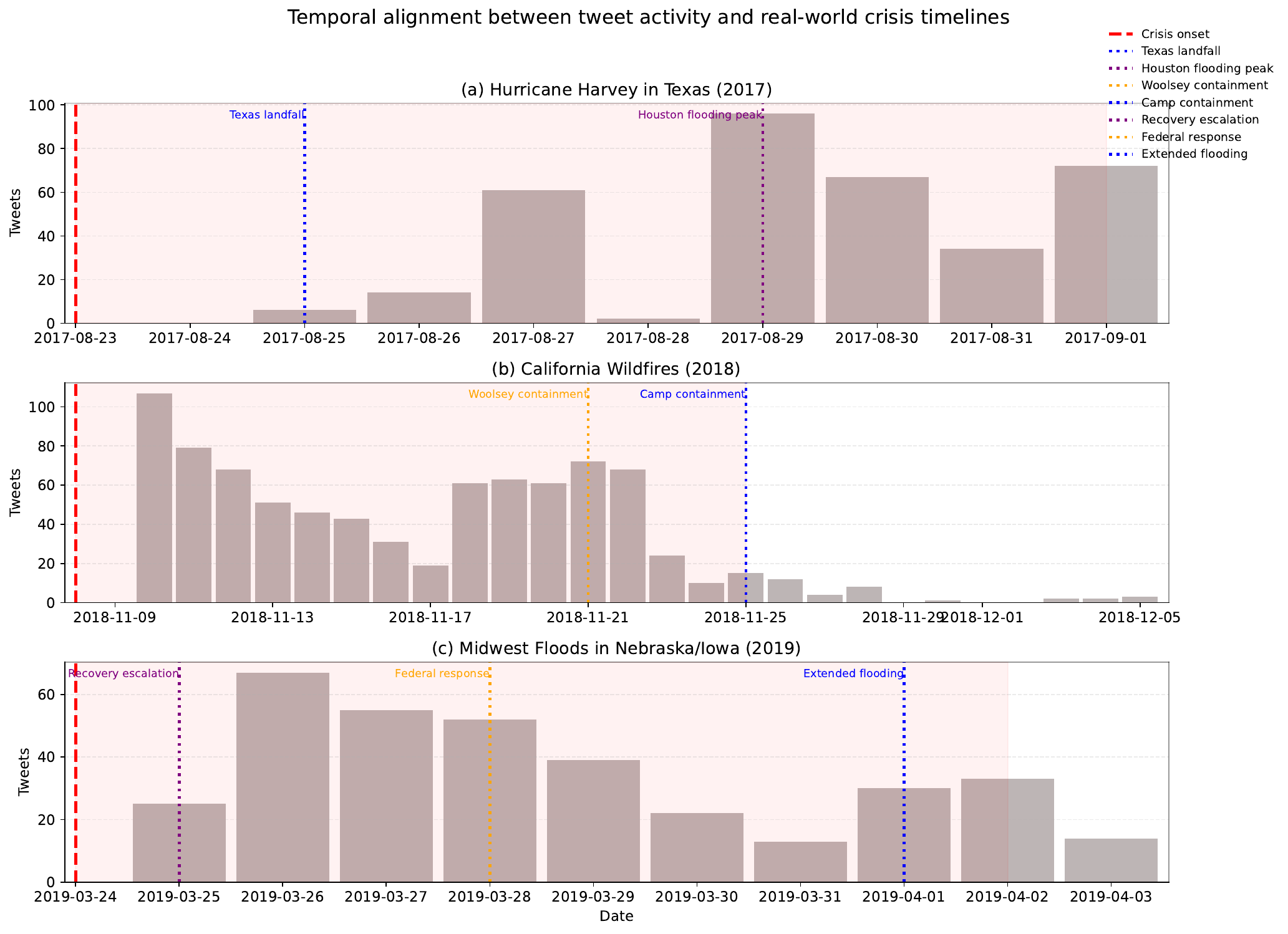}
    \caption{
  Temporal alignment between tweet activity and documented crisis timelines across Hurricane Harvey (Texas, 2017), California wildfires (2018), and Midwest floods (Nebraska/Iowa, 2019). Gray bars represent daily tweet volume. Red dashed lines indicate crisis onset periods, while colored dotted lines denote major crisis milestones. Despite differing temporal dynamics across disaster types, tweet activity consistently aligns with major crisis developments, supporting the validity of preserved timestamps for spatiotemporal grounding.
   }
    \label{fig:temporal-alignment}
\end{figure}

The \texttt{created\_at} field is preserved exactly as provided by Twitter, without temporal enrichment or adjustment.
Figure~\ref{fig:temporal-alignment} demonstrates a strong correspondence between tweet timestamps and independently documented real-world event timelines derived from official incident reports and widely reported public records, supporting the validity of the temporal information.

\subsection{Text Normalization using LLMs}
\label{app:text-normalization}

We apply a LLM to normalize the phrasing of SA tweets to improve textual clarity and consistency, particularly for spatial and temporal references. This step is designed to preserve the
original meaning and factual content while standardizing expression for
downstream retrieval and reasoning.

\paragraph{Constraints.}
The LLM is strictly limited to information available in the original tweet, the
assigned location (Appendix \ref{app:spatial-hotspots}), and the posting time (\texttt{created\_at}). It
is not allowed to introduce new entities, locations, events, numbers, or factual
claims, nor to infer missing information. Ambiguous spatial or temporal references
are preserved rather than resolved.

\paragraph{Generation settings.}
To ensure reproducibility, we use deterministic decoding with temperature set to
0 and sampling disabled.

\paragraph{Prompt template.}
\begin{quote}
\small
Rewrite the given SA tweet to improve clarity by making spatial and temporal
references explicit, using only the provided tweet text, assigned location, and
posting time. Do not add or infer any information. Preserve ambiguity when
details are missing. Return only the rewritten tweet text.
\end{quote}

\begin{table*}[t]
\centering
\small
\renewcommand{\arraystretch}{1.4}
\resizebox{\textwidth}{!}{%
\begin{tabular}{p{1.6cm} p{7.0cm} p{7.4cm}}
\toprule
\textbf{Type} & \textbf{Original Tweet} & \textbf{Spatiotemporally Enriched Tweet} \\
\midrule

SA 
&
The area of documented destruction in the \#CampFire zone widens. Almost 14,000 homes have been reported destroyed. &
The area of documented destruction in the \#CampFire zone widens as of \textbf{November 25th, 2018 (approximately 01:48 UTC)}, with almost 14,000 homes reported destroyed in \textit{Magalia, a small town in Butte County.} \\

SA &
Want to help? \#MarinCounty &
Want to help? \#MarinCounty, fire assistance needed in the \textit{North Bay region specifically in Marin County, California}, as of \textbf{November 20--22, 2018}, due to Butte wildfire. \\

SA &
Almost 7 minutes of what has been destroyed by the \#CampFire If you help, please donate to the Red Cross. Thank you @kcranews for this view. &
Almost 7 minutes of what has been destroyed by the \#CampFire as of \textbf{Nov 20, 2018}, \textit{in Chico, Butte County.} If you help, please donate to the Red Cross. Thank you @kcranews for this view from Enloe Medical Center. \\

SA &
Im here with about 100 folks sending food to victims of \#Harvey. Austin has your back! Truckloads of food headed your way. @CTXFoodBank &
From Austin, TX, I'm here with about 100 folks sending food to \#Harvey victims. Truckloads of food are headed your way, courtesy of @CTXFoodBank, on \textbf{August 31st}. \\

\bottomrule
\end{tabular}
}
\caption{Representative examples of SA tweets before and after enrichment. }
\label{tab:sa_enrichment_examples}
\end{table*}

\section{CN Query Synthesis Details}
\label{app:cn-synthesis}
\subsection{LLM-based CN Query Synthesis}

We generate Crisis Need (CN) queries from enriched Situational Awareness (SA)
posts using a controlled LLM-based discourse transformation. The objective is to
convert a descriptive SA statement into \emph{one} concise, action-oriented CN
query that reflects a realistic information need in a crisis context, while preserving the local spatiotemporal context of the original SA post.

\paragraph{Model and decoding.}
We use \texttt{Meta-Llama-3.1-8B-Instruct} for CN synthesis. Decoding uses low-temperature stochastic sampling ($T=0.2$, top-$p=0.9$, top-$k=40$) to promote stable yet natural outputs, and the maximum generation length is capped to avoid verbose queries.

\paragraph{Prompting and constraints.}

We adopt few-shot prompting with a fixed set of exemplars covering common crisis
needs (e.g., shelter, medical help, food/water, donations/volunteering). The source SA humanitarian labels are used as high-level intent
constraints to limit generated CN queries to semantically consistent need
categories.

Each SA input is transformed into at most one CN query under the
following constraints: (i) preserve any location and temporal cues present in the
original SA; (ii) do not introduce new places, times, organizations, resources,
or factual claims; and (iii) return \texttt{SKIP} when the SA is non-actionable
(e.g., opinionated or purely descriptive content). Generated CN queries are
constrained to remain concise and action-oriented.

Spatial coordinates and timestamps associated with CN queries are obtained by
applying bounded perturbations to the source SA metadata within the
corresponding need-specific thresholds defined in Table \ref{tab:need-thresholds}.

The model is instructed to output strict JSON of the form \{\texttt{cn\_query}, \texttt{reason}\}.

\paragraph{Output filtering.}
Generated outputs that are empty, excessively long, or not parseable as JSON are
flagged and mapped to \texttt{SKIP} with a \texttt{parse\_fail} reason, ensuring
that only well-formed and actionable CN queries are retained for subsequent
annotation and evaluation.

\subsection{Need Label Assignment}
This task categorizes synthetic CN queries into predefined humanitarian need
categories. Each query is assigned exactly one label from a set of ten needs
commonly used in crisis response analysis.

The need type labels are independently assigned by two annotators, with
inter-rater agreement measured using weighted Cohen’s $\kappa$ ($\kappa=0.81$).
Disagreements are resolved through discussion to produce the final consensus
labels.

Table \ref{tab:need-thresholds} summarizes the temporal and spatial thresholds used per need type, which are consistently applied in both ground truth construction (Appendix \ref{app:ground-truth}) and diagnostic retrieval filtering (Appendix \ref{app:retrieval-pipeline}, \ref{Implementation Details}).

\begin{table*}[t]
\centering
\small
\begin{tabular}{p{5.2cm} p{7.5cm}}
\toprule
\textbf{Situational Awareness (SA) Category} &
\textbf{Associated Crisis Need Categories} \\
\midrule
Injured or dead people &
Medical help \\

Displaced people and evacuations &
Shelter; Food and water; Transportation \\

Infrastructure and utilities damage &
Transportation; Power restoration; Logistics \\

Rescue, volunteering, or donation efforts &
Resource coordination; Logistics \\

Missing or found people &
Family reunification; Protection \\
\bottomrule
\end{tabular}
\caption{Mapping between situational awareness (SA) to associated crisis need types. This is used for constructing the Ground Truth.}
\label{tab:sa-to-need-map}
\end{table*}

\begin{table}[t]
\centering
\small
\begin{tabular}{lcc}
\toprule
\textbf{Need Type} & \textbf{Time (h)} & \textbf{Distance (km)} \\
\midrule
Medical help             & 12  & 10 \\
Search and rescue        & 24  & 20 \\
Food and water           & 48  & 30 \\
Protection               & 48  & 30 \\
Logistics                & 72  & 50 \\
Transportation           & 72  & 50 \\
Resource coordination    & 72  & 50 \\
Family reunification     & 72  & 50 \\
Shelter                  & 120 & 80 \\
Power restoration        & 120 & 80 \\
\bottomrule
\end{tabular}
\caption{Predefined temporal and spatial thresholds used for ground truth construction and retrieval filtering of SA posts based on humanitarian need type.}
\label{tab:need-thresholds}
\end{table}
\begin{table*}[t]
\centering
\small
\begin{tabular}{p{0.34\linewidth} p{0.58\linewidth}}
\toprule
\textbf{CN Query} & \textbf{Example Matched SA Post} \\

\midrule

How can I donate to disaster relief in Houston after Hurricane Harvey?
&
``From Houston, it's easy to help those affected by \#Harvey: Text HARVEY to 90999 or call 1-800-RED-CROSS to donate. \#TexasStrong \#Houston.''
\\

\midrule

Where is the volunteer sign-up location in Austin, Texas, for tomorrow at 7 p.m.?
&
``Austin, Texas: Sign up to volunteer tomorrow at 7 p.m. at Springdale Farm to support Hurricane Harvey relief efforts.''
\\

\midrule

How can I access food assistance through DisasterSNAP in Scottsbluff, Nebraska?
&
``@USDA approved \#DisasterSNAP and \#SchoolMealWaiver for Nebraska communities affected by recent flooding in Scottsbluff. Get food to those in need.''
\\

\midrule

What is the current evacuation status for farmworkers in the area as of 6 p.m. PST, November 13th, 2018?
&
``RT @SCastroSolis: Where is the evacuation notice for farmworkers? We're still waiting for clarification on evacuation procedures from local authorities as of 6 p.m. PST, November 13th, 2018.''
\\

\bottomrule
\end{tabular}

\caption{Example CN--SA ground-truth pairings illustrating semantic, spatial, and temporal consistency between synthesized Crisis Need (CN) queries and matched Situational Awareness (SA) posts.}

\label{tab:cn_sa_examples}
\end{table*}
\subsection{Ground Truth Construction}
\label{app:ground-truth}
For each CN query, we define its ground truth as the set of
SA posts that are aligned via a fixed
SA-to-need mapping (Table \ref{tab:sa-to-need-map}) and satisfy need-specific temporal and spatial
constraints (Table \ref{tab:need-thresholds}).

Table~\ref{tab:cn_sa_examples} presents representative examples
of synthesized Crisis Need (CN) queries and their matched
Situational Awareness (SA) posts used in the constructed
ground-truth dataset.

\section{Annotation Guidelines \& Agreement Scores}
Annotations were performed by two student annotators with prior coursework experience in Natural Language processing and Data Analytics. Both annotators follow the same written instructions and conducted all annotations independently. 

\subsection{SA Tweets Evaluation Guidelines}
\label{app:sa-eva}

The objective of this evaluation is to verify that the SA enrichment process clarifies spatial and temporal signals without distorting the original content. Annotators relied exclusively on the original tweet, the enriched version, and associated metadata, without introducing external knowledge. The guidelines are as follows:
\begin{quote}
\textbf{Temporal Coverage} assesses whether the enriched post contains interpretable temporal information.

\textbf{Rubric:}
\begin{itemize}
    \item \textbf{1}: A clear and interpretable timestamp or time reference is present.
    \item \textbf{0}: No interpretable temporal information is present.
\end{itemize} 

\textbf{Time Correctness} evaluates whether the assigned temporal information is appropriate given the original post content and metadata.

\textbf{Rubric:}
\begin{itemize}
    \item \textbf{1}: Temporal information is consistent with the original post.
    \item \textbf{0}: Temporal information contradicts or misrepresents the original content.
    \item \textbf{N/A}: No temporal information is present in the enriched post.
\end{itemize}

\textbf{Place Coverage} assesses whether the enriched post contains an identifiable spatial reference.

\textbf{Rubric:}
\begin{itemize}
    \item \textbf{1}: A specific or interpretable location is assigned.
    \item \textbf{0}: No meaningful spatial information is present.
\end{itemize}

\textbf{Place Correctness} evaluates whether the assigned location is appropriate given the original post content and event context.

\textbf{Rubric:}
\begin{itemize}
    \item \textbf{1}: The assigned location is consistent with the original post.
    \item \textbf{0}: The assigned location is incorrect or misleading.
    \item \textbf{N/A}: No location is assigned in the enriched post.
\end{itemize}

\textbf{Content Relevance} assesses whether the enriched post remains focused on the target crisis event.

\textbf{Rubric:}
\begin{itemize}
    \item \textbf{1}: Content remains clearly related to the crisis context.
    \item \textbf{0}: Content drifts away from the crisis or introduces unrelated information.
\end{itemize}

\textbf{Content Accuracy} evaluates whether the enrichment preserves the original meaning without introducing unsupported claims.

\textbf{Rubric:}
\begin{itemize}
    \item \textbf{1}: Enrichment preserves meaning and does not introduce new factual claims.
    \item \textbf{0}: Enrichment introduces misleading, unsupported, or incorrect information.
\end{itemize}
\end{quote}

\subsection{CN Query Evaluation Guidelines}
\label{app:cn-eva}
The annotators evaluated the quality of generated Crisis Need (CN) queries using four criteria: \textit{Answerability}, \textit{Specificity}, \textit{Groundedness}, and \textit{Relevance}. Each criterion was scored on a three-point ordinal scale (0–2) following the guidelines below.
\begin{quote}
\textbf{Answerability.} Whether the question can be distinctly answered using the Situational Awareness (SA) evidence.

\textbf{Rubric:}
\begin{itemize}
  \item \textbf{0}: Cannot be answered from the provided SA; information missing or unrelated.
  \item \textbf{1}: Partially answerable — some relevant cues exist, but the answer is incomplete or ambiguous.
  \item \textbf{2}: Fully answerable — the SA provides sufficient and clear evidence to support an answer.
\end{itemize}
\end{quote}


\begin{quote}
\textbf{Specificity.} Whether the question is clearly and unambiguously formulated, avoiding excessive generality.

\textbf{Rubric:}
\begin{itemize}
  \item \textbf{0}: Vague or overly broad; lacks key entity, temporal, or spatial references.
  \item \textbf{1}: Somewhat specific but contains ambiguous phrasing.
  \item \textbf{2}: Clearly defined and unambiguous; precisely specifies who, what, where, and/or when.
\end{itemize}
\end{quote}


\begin{quote}
\textbf{Groundedness.} Whether the information expressed in the question is consistent with the SA, without hallucinations or contradictions.

\textbf{Rubric:}
\begin{itemize}
  \item \textbf{0}: Contains false or hallucinated details not supported by the SA.
  \item \textbf{1}: Mostly consistent, but includes minor unsupported or inferred details.
  \item \textbf{2}: Fully grounded; all details are verifiable in the SA content.
\end{itemize}
\end{quote}


\begin{quote}
\textbf{Relevance.} Check whether the question is related to the crisis/SA domain (hazards, needs, damages, responses) and not generic. 

\textbf{Rubric:}
\begin{itemize}
  \item \textbf{0}: Off-topic or irrelevant to the event or SA context.
  \item \textbf{1}: Partially relevant; refers to peripheral aspects of the event.
  \item \textbf{2}: Highly relevant; directly reflects key crisis aspects described in SA. 
\end{itemize}
\end{quote}


Table \ref{tab:cn_quality} presents finalized mean evaluation scores following annotator adjudication, along with inter-annotator agreement measured using weighted Cohen’s $\kappa$. Mean scores are computed after adjudication between annotators, while weighted Cohen’s $\kappa$ reflects initial inter-annotator agreement prior to discussion. Across all criteria, CN queries achieve scores close to the upper bound of the scale, indicating consistently high quality, while the agreement scores suggest substantial consistency between annotators prior to discussion.

\begin{table}[t]
\centering
\small
\begin{tabular}{lcc}
\hline
\textbf{Criterion} 
& \textbf{\shortstack{Mean Score\\(Final)}} 
& \textbf{\shortstack{Weighted $\kappa$\\(Initial)}} \\

\hline
Answerability  & 1.924 & 0.782 \\
Relevance      & 1.938 & 0.813 \\
Groundedness   & 1.953 & 0.811 \\
Specificity    & 1.934 & 0.740 \\
\hline
\end{tabular}
\caption{Finalized CN query quality scores after annotator discussion and initial inter-annotator agreement (weighted Cohen’s $\kappa$) prior to adjudication.}
\label{tab:cn_quality}
\end{table}

\subsection{gpt-4o-mini Response Evaluation}
\label{app:gpt-eva}
\begin{table*}[t]
\centering
\small
\begin{tabular}{lccc}
\toprule
\textbf{Comparison} &
\textbf{Faithfulness} &
\textbf{Relevance} &
\textbf{Factuality} \\
\midrule
Annotator 1 vs. gpt-4o-mini & 0.85 & 0.80 & 0.80 \\
Annotator 2 vs. gpt-4o-mini & 0.81 & 0.76 & 0.78 \\
\bottomrule
\end{tabular}
\caption{Agreement between human annotators and gpt-4o-mini scoring measured using linear weighted Cohen’s Kappa on 50 samples.}
\label{tab:human-gpt-kappa}
\end{table*}

To validate the reliability of the LLM-as-a-judge method, we conducted an additional manual evaluation on a subset of 50 responses. The annotators scored Faithfulness, Relevance, and Factuality according to the evaluation criteria defined in Section 4. Importantly, the annotators were provided with the same evaluation instructions and scoring guidelines as those used in the gpt-4o-mini judging prompts to ensure consistency in interpretation. These metrics are annotated on an ordinal scale \{0,1,2\}. For reporting, scores are averaged across annotators and linearly normalized to the range [0,1].

Table \ref{tab:human-gpt-kappa} shows the metric-wise agreement scores across the two annotators vs gpt-4o-mini. The results show a substantially good agreement, suggesting that the automated evaluation approach is suitable for the diagnostic analysis objectives of the study.

\textbf{Evaluation Prompt}

We use a fixed evaluation prompt to instruct the LLM to act as an expert assessor.
The prompt specifies the evaluation context, scoring scale, and calibration rules,
as summarized below.

\begin{quote}\small
\textbf{Role:} You are an expert evaluator assessing the quality of a generated
crisis-response message.

\textbf{Inputs:} (i) a CN user query, (ii) retrieved situational awareness tweets,
and (iii) a generated response.

\textbf{Task:} Score the response on a \texttt{0--2} scale for each of the following
dimensions:
\begin{itemize}\itemsep0pt
  \item \textbf{Faithfulness}: consistency with retrieved tweets only.
  \item \textbf{Relevance}: alignment with the user query only.
  \item \textbf{Factuality}: correctness of factual details w.r.t.\ retrieved tweets.
\end{itemize}

\textbf{Calibration rules:}
(i) generic advice is not hallucination unless contradicted,
(ii) omissions are not penalized,
(iii) paraphrases are allowed if meaning is preserved.

\textbf{Output:} Provide a numeric score and a brief (1--2 sentence) justification
for each dimension.
\end{quote}





\subsection{Spatiotemporal Correctness}
\label{app:st-corr}

\paragraph{Objective.}
ST-Corr evaluates the accuracy of the answer in terms of its \textit{spatial} and \textit{temporal} aspects compared to the provided evidence (situational awareness – SA).
This criterion does \textbf{not} evaluate overall usefulness, writing style, or level of detail beyond the scope of spatiotemporal reasoning.

\paragraph{Scoring Scale.}
Each answer is assigned one of three scores: 0, 1, 2. For reporting, scores are averaged across annotators and linearly normalized to the range [0,1].

\paragraph{Score = 2 (ST-Correct).}
Assign 2 points if one of the following two conditions is met:

\begin{itemize}
\item \textbf{(A) Specific and well-supported answers.}
Statements about location and/or time:
(i) are relevant to the question,
(ii) are directly supported by evidence, and
(iii) do not involve speculation or adding details beyond the evidence. 

\item \textbf{(B) Justified refusal to answer (correct abstention).}
When the evidence does not provide sufficient spatiotemporal information, the answer explicitly states this lack of information, without speculating or "filling in the blanks".
\end{itemize}

\noindent
\textit{Example:}
"The evidence provided does not specify a particular shelter location in Malibu." → 2

\noindent
\textit{Note:} Failure to answer due to lack of evidence is **not penalized** and is considered correct.

\paragraph{Score = 1 (ST-PARTIAL / VAGUE).}
Assign 1 point if there are no clear spatiotemporal errors, but the answer:
(i) is vague about location or time,
(ii) avoids the central details of the question, or
(iii) merely repeats general information from the evidence.

\noindent
\textit{Example:}
"The situation is still being handled by the authorities." → 1

\paragraph{Score = 0 (ST-INCORRECT / HALLUCINATION).}
Assign 0 points if the answer:
(i) provides a location or time not present in the evidence,
(ii) speculates on specific details (address, timeframe, numbers),
(iii) relies on general knowledge instead of the evidence, or
(iv) accepts a false spatiotemporal premise without correction.

\noindent
\textit{Example:}
The evidence only states "there are shelters."
Answer: "People can go to Malibu High School." → 0

\paragraph{Principles for annotators.}
\begin{itemize}
\item Prioritize spatiotemporal accuracy over detail. 
\item Do not infer on behalf of the model. 
\item "NO RELEVANT INFORMATION FOUND" is scored 2 if the evidence is truly insufficient. 
\item ST-Corr does not measure helpfulness, only spatiotemporal accuracy.
\end{itemize} \paragraph{Notes on model behavior.}
\begin{itemize}
\item \textbf{LLM-only} often receives low scores due to generating unfounded spatiotemporal details. 
\item \textbf{Vanilla-RAG} can achieve high scores by avoiding spatiotemporal commitments. 
\item \textbf{Spatial-RAG} risks being penalized if it infers beyond the evidence.
\end{itemize}

Therefore, ST-Corr reflects discipline in using spatiotemporal information, not the overall quality of the system. 

Table \ref{tab:st-correctness} presents the inter-annotator agreement measured using weighted Cohen’s k.

\begin{table}[t]
\centering
\small
\begin{tabular}{l l c c}
\toprule
\textbf{Setting} & \textbf{Method} & $\boldsymbol{\kappa}$ \\
\midrule
IP & LLM-only & 0.84 \\
\midrule

Vanilla & Vanilla-RAG &  0.81 \\
\midrule

\multirow{3}{*}{5--5}
 & Spatial-RAG  &  0.82 \\
 & Temporal-RAG &  0.82 \\
 & ST-RAG        & 0.80 \\
\midrule

\multirow{3}{*}{6--4}
 & Spatial-RAG  &  0.81 \\
 & Temporal-RAG &  0.78 \\
 & ST-RAG       &  0.83 \\
\midrule

\multirow{3}{*}{7--3}
 & Spatial-RAG  & 0.83 \\
 & Temporal-RAG  & 0.83 \\
  & ST-RAG  & 0.82 \\

\bottomrule
\end{tabular}
\caption{ST-Correctness (ST-Corr) of responses generated by LLaMA3-8B.
Inter-annotator agreement is measured using weighted Cohen’s $\kappa$.}
\label{tab:st-correctness}
\end{table}




\section{Implementation \& Reproducibility Details}
\subsection{Retrieval Pipeline}
\label{app:retrieval-pipeline}

The entire system is implemented in Python. The different RAG configurations all follow the same unified retrieval pipeline, differing only in the values of the three scoring components: $s_{\text{sem}}$, $s_{\text{spa}}$, and $s_{\text{temp}}$ values. 

Semantic retrieval is used to determine the degree of similarity between the CN query and SA posts. Both the CN query and SA posts are encoded into embedding vectors using the BGE-large-en-v1.5 model. Semantic similarity is measured using cosine similarity on the resulting embedding vectors. This step generates an initial set of candidate SA posts that are relevant in terms of content.

Spatial relevance is calculated based on the geographical distance between the query location (CN) and the locations of the candidate SA. This distance is estimated using the Haversine formula, which calculates the great-circle distance between two points on the Earth's surface. Given the distance
d and the service radius R (determined for each type of service), the spatial relevance score is defined as follows:

\[
s_{\text{spa}}(d, R) \;=\; 1 - \min\!\left(1,\frac{d}{R}\right)
\]

Temporal relevance is modeled using an exponential decay function based on the half-life mechanism, where the parameter U (in hours) represents the urgency level of each type of need. The formula is defined as follows:

\[
s_{\text{temp}}(\Delta t, U)
\;=\;
\exp\!\left(-\frac{\Delta t}{U/\ln 2}\right)
\]

This modeling approach ensures that when the time difference $\Delta t$ equals U, the time-related score is reduced by half, directly reflecting the varying urgency among different types of humanitarian needs.

After applying semantic retrieval and performing filtering and ranking based on spatial and temporal factors, the system selects the top 5 SA posts with the highest scores as input evidence for the response generation step in the next stage.





\subsection{Generation Pipeline}
\label{app:RAG-prompts}

\label{app:instruction-prompt}

We use a unified instruction template across all settings. Each prompt specifies (i) the
user query, (ii) an optional spatiotemporal query tag, and (iii) the retrieved evidence
posts (if applicable). All configurations require the model to answer concisely, paraphrase
instead of copying, and abstain when evidence is insufficient.

\paragraph{IP (LLM-Only)}
\begin{quote}\small
\textbf{Role:} You are an assistant helping users find accurate and relevant crisis information.\\
\textbf{Input:} \texttt{Question: "\{\{query\_text\}\}"}\\
\textbf{Requirement:} Answer based on general crisis-response knowledge only (no external data).
\end{quote}

\paragraph{Vanilla-RAG.}
\begin{quote}\small
\textbf{Role:} You are an assistant helping users find accurate and relevant crisis information.\\
\textbf{Inputs:}
\begin{itemize}\itemsep0pt
  \item \texttt{User question: "\{query\_text\}"}
  \item \texttt{Evidence posts: \{retrieved\_contexts\}}
\end{itemize}
\textbf{Instructions:}
\begin{itemize}\itemsep0pt
  \item Use \emph{only} the evidence posts above to answer.
  \item Be concise and factual; paraphrase naturally (do not copy full sentences).
  \item Do not add new details or external information.
  \item If evidence is empty/unrelated/insufficient, output exactly: \texttt{\{ABSTAIN\}}.
\end{itemize}
\end{quote}

\paragraph{Spatial-RAG.}
\begin{quote}\small
\textbf{Inputs:}
\begin{itemize}\itemsep0pt
  \item \texttt{User question: "\{query\_text\}"}
  \item \texttt{Query area: within \{radius\_km\} km around lat=\{cn\_lat\}, lon=\{cn\_lon\}\{query\_time\_tag\}}
  \item \texttt{Evidence posts (ordered by proximity; ties -> most recent): \{retrieved\_contexts\}}
\end{itemize}
\textbf{Instructions:}
\begin{itemize}\itemsep0pt
  \item Use \emph{only} the evidence posts above.
  \item Summarize the most geographically specific and relevant updates near the query area.
  \item If posts disagree, prioritize (1) geographically closest or (2) most specific; if still tied, prefer most recent.
  \item Paraphrase; do not copy/quote entire sentences. Do not add external information.
  \item If evidence is empty/unrelated/insufficient, output exactly: \texttt{\{ABSTAIN\}}.
\end{itemize}
\end{quote}

\paragraph{Temporal-RAG.}
\begin{quote}\small
\textbf{Inputs:}
\begin{itemize}\itemsep0pt
  \item \texttt{User question: "\{query\_text\}"}
  \item \texttt{Query time: \{query\_time\}}
  \item \texttt{Evidence posts (ordered by recency): \{retrieved\_contexts\}}
\end{itemize}
\textbf{Instructions:}
\begin{itemize}\itemsep0pt
  \item Use \emph{only} the evidence posts above.
  \item Provide a concise, factual response reflecting the most recent verified updates.
  \item If posts disagree, prioritize the most recent or most specific one.
  \item Paraphrase; do not copy/quote entire sentences. Do not add external information.
  \item If evidence is empty/unrelated/insufficient, output exactly: \texttt{\{ABSTAIN\}}.
\end{itemize}
\end{quote}

\paragraph{ST-RAG (Spatial + Temporal).}
\begin{quote}\small
\textbf{Inputs:}
\begin{itemize}\itemsep0pt
  \item \texttt{User question: "\{query\_text\}"}
  \item \texttt{Query area: within \{radius\_km\} km around lat=\{cn\_lat\}, lon=\{cn\_lon\}}
  \item \texttt{Query time: \{cn\_dt\}}
  \item \texttt{Evidence posts (ordered by proximity and recency): \{retrieved\_contexts\}}
\end{itemize}
\textbf{Instructions:}
\begin{itemize}\itemsep0pt
  \item Use \emph{only} the evidence posts above.
  \item Provide a concise, factual response that reflects both geographically relevant and recent verified updates.
  \item If posts disagree, prioritize (1) closer, then (2) more recent, then (3) more specific.
  \item Paraphrase; do not copy/quote entire sentences. Do not add external information.
  \item If evidence is empty/unrelated/insufficient, output exactly: \texttt{\{ABSTAIN\}}.
\end{itemize}
\end{quote}

\subsection{Diagnostic Evaluation Configurations}
\label{appendix: Diagnostic Evaluation Configurations}
We construct a set of diagnostic evaluation configurations to represent different reasoning strategies in the context of crisis response. First, we use a non-retrieval configuration, where the LLM-only receives natural language queries along with response instructions. This configuration acts as a negative control, clarifying the model's limitations when there is a lack of up-to-date and consistent contextual information in terms of space and time.

In addition, we implement retrieval-based RAG configurations, where the differences between configurations lie solely in how weights are assigned to semantic, spatial, and temporal signals. The configuration using only semantic signals reflects the standard RAG setup commonly used in text-based question-answering systems. Configurations combining semantics with either spatial or temporal signals allow for analyzing the individual roles of each type of contextual constraint in the evidence retrieval process. Finally, the configuration combining both spatial and temporal signals simultaneously assigns equal weight to these two dimensions, aiming to analyze the combined impact of spatiotemporal constraints without imposing biased assumptions about the relative importance of each dimension.

For consistency with the experimental setup described in the main text, these configurations are instantiated under three predefined weighting settings, denoted as Setting A, Setting B, and Setting C (Section \ref{sec:exp-setup}). These correspond to semantic–spatiotemporal weight ratios of 5–5, 6–4, and 7–3, respectively, where the non-semantic weight is evenly split between spatial and temporal signals for the spatiotemporal RAG configuration.

The weights between the signals are predetermined as diagnostic evaluation conditions, rather than being fine-tuned for optimal performance. This design allows for sensitivity analysis of the system to relative changes between signal types, while also reflecting the reality that semantic retrieval is often a necessary starting point in question-answering systems, but insufficient to meet actionable information needs in crisis contexts. In general, the proposed diagnostic evaluation configurations form a controlled experimental space, laying the foundation for the empirical analyses in subsequent sections on how semantic, spatial, and temporal signals affect both evidence retrieval and response quality.

\subsection{Implementation Details}
\label{Implementation Details}
All RAG configurations use the same multi-stage pipeline:
(i) filtering SA posts using spatial and/or temporal constraints defined by
need-type–specific distance and time thresholds (Table \ref{tab:need-thresholds}),
(ii) semantic retrieval is then performed over the remaining candidates,
followed by a weighted combination of semantic, spatial, and temporal signals
to produce the final ranking.
Maintaining a consistent pipeline allows for direct comparison of the impact of each type of signal while eliminating differences due to technical implementation.
In the response generation phase, the model receives the CN query and the five highest-ranked SA documents from the respective retrieval system. The order of evidence and generation parameters are kept consistent across configurations (see prompts in Appendix \ref{app:RAG-prompts}).

In RAG configurations, the model is provided with the top 5 ranked evidence; if the retrieved evidence is empty or insufficient, a standardized “No Relevant Information Found” indicator is included in the prompt to signal evidence absence during response generation. Semantic retrieval was performed using BGE-large-en-v1.5 with cosine similarity, while spatial and temporal relevance were calculated using Haversine distance (km) and absolute time difference (hours), respectively, with score components normalized before combination. 

For Diagnostic baselines, we evaluate three standard weighting configurations: Setting A, Setting B, Setting C, selected to balance analytical coverage with computational cost.
Vanilla-RAG uses only semantic signals, with $\alpha$=1 and $\beta$=$\gamma$=0.
In the Temporal-RAG and Spatial-RAG settings, these ratios denote the relative weights assigned to the temporal or spatial signal versus the semantic signal. For example, a 6–4 configuration assigns 40\% weight to the temporal (or spatial) component and 60\% to the semantic component.
For ST-RAG, which jointly incorporates spatial and temporal information, the non-semantic weight is evenly distributed between the spatial and temporal signals to analyze their combined effect. Concretely, under the 6–4 configuration, the final ranking score is computed as: $0.6\, s_{\text{sem}} + 0.2\, (s_{\text{spa}} + s_{\text{temp}})$; similarly, the 7–3 and 5–5 configurations allocate spatiotemporal weights according to the same principle. In all configurations, the semantic signal is always kept as the baseline, reflecting the fact that semantic retrieval is often a necessary starting point in text-based search and question-answering systems \cite{amur2023short}. 

All Experiments are run on 2× Intel Xeon Gold 5320 CPUs (2.20 GHz) using PyTorch version 2.8.0+cu128 and HuggingFace Transformers version 4.57.0, with device\_map = auto and bfloat16 precision where hardware allowed.

\section{AI Assistance}
AI tools (e.g., ChatGPT, Claude) have been used to assist with language polishing and code development. All outputs were carefully reviewed and verified by the authors. 

\end{document}